\documentclass[conference]{IEEEtran}
\IEEEoverridecommandlockouts

\usepackage{amsthm}

\usepackage{enumitem}
\usepackage{xspace}
\usepackage[caption=false]{subfig}
\usepackage{multirow}
\usepackage{colortbl}
\usepackage{array}
\usepackage[linesnumbered,ruled,vlined]{algorithm2e}
\usepackage{booktabs}
\newcolumntype{C}[1]{>{\centering\arraybackslash}p{#1}}
\usepackage{soul}
\usepackage{pifont}
\usepackage{tabularx}
\usepackage{dsfont}
\usepackage{longtable}
\usepackage[hidelinks]{hyperref}
\usepackage{cite}
\usepackage{amsmath,amssymb,amsfonts}
\usepackage{graphicx}
\usepackage{textcomp}
\usepackage{xcolor}
\usepackage{adjustbox}

\def\BibTeX{{\rm B\kern-.05em{\sc i\kern-.025em b}\kern-.08em
    T\kern-.1667em\lower.7ex\hbox{E}\kern-.125emX}}

\usepackage{comment}
    
\begin{document}

\title{Air Pollution Nowcasting via Multimodal Learning with Temporal and Visual Data}

\DeclareRobustCommand*{\IEEEauthorrefmark}[1]{%
  \raisebox{0pt}[0pt][0pt]{\textsuperscript{\footnotesize #1}}%
}




\author{
\IEEEauthorblockN{
Sojeong Kim\IEEEauthorrefmark{1}\textsuperscript{\footnotesize *}\thanks{{\footnotesize *}Equal Contributions},
Jaewan Chun\IEEEauthorrefmark{1}\textsuperscript{\footnotesize *},
Jongha Lee\IEEEauthorrefmark{1}\textsuperscript{\footnotesize *},
Sung-Chul Hong\IEEEauthorrefmark{2}, \\
Jae-Bum Lee\IEEEauthorrefmark{2}, 
Seung-Hee Eun\IEEEauthorrefmark{2}, 
Yonghee Lee\IEEEauthorrefmark{2},
Kijung Shin\IEEEauthorrefmark{1}
}

\IEEEauthorblockA{\IEEEauthorrefmark{1}Kim Jaechul Graduate School of AI, KAIST
}

\IEEEauthorblockA{\IEEEauthorrefmark{2}Air Quality Forecasting Center, National Institute of Environmental Research\\
\IEEEauthorrefmark{1}\{kimsojeong, jjwpalace, jhsk777, kijungs\}@kaist.ac.kr,
\IEEEauthorrefmark{2}\{schong, gercljb, eunshee, lyhee94\}@korea.kr
}


}

\maketitle


\setcounter{footnote}{0}
\renewcommand{\thefootnote}{\arabic{footnote}}

\newcommand\green[1]{\textcolor{black}{#1}}
\newcommand\brown[1]{\textcolor{black}{#1}}
\newcommand\purple[1]{\textcolor{black}{#1}}

\newcommand\violet[1]{\textcolor{violet}{#1}}

\definecolor{algblue}{RGB}{0, 0, 255}
\newcommand\algblue[1]{\textcolor{algblue}{#1}}
\newcommand{\algblueline}[1]{\textcolor{algblue}{\hfill\footnotesize$\blacktriangleright$~#1}}

\newcommand{\fitwattr}{\textsc{NoAHFit}\xspace}
\newcommand{\hypercl}{\textsc{HyperCL}\xspace}
\newcommand{\hyperpa}{\textsc{HyperPA}\xspace}
\newcommand{\hyperff}{\textsc{HyperFF}\xspace}
\newcommand{\hyperlap}{\textsc{HyperLAP}\xspace}
\newcommand{\hyperdk}{hyper d\textsc{K}-series\xspace}
\newcommand{\thera}{\textsc{THera}\xspace}
\newcommand{\hycosbm}{\textsc{HyCoSBM}\xspace}
\newcommand{\hyrec}{\textsc{HyRec}\xspace}
\newcommand{\methodm}{\textsc{EDGE}$_\mathrm{M}$\xspace}
\newcommand{\methodd}{\textsc{EDGE}$_\mathrm{D}$\xspace}

\definecolor{rankone}{RGB}{0,176,240}
\definecolor{ranktwo}{RGB}{0,255,0}
\definecolor{rankthree}{RGB}{255,255,0}
\definecolor{textyellow}{rgb}{1, 0.86275, 0.23529}

\definecolor{real}{RGB}{200,200,200}   
\definecolor{method}{RGB}{214,39,40}

\definecolor{verylightgray}{gray}{0.9}

\definecolor{orange}{RGB}{255, 170, 51}
\colorlet{transorange}{orange!50}
\newcommand{\hlorange}[1]{{\sethlcolor{transorange}\hl{#1}}}

\definecolor{blue}{RGB}{58, 102, 177}
\colorlet{transblue}{blue!50}
\newcommand{\hlblue}[1]{{\sethlcolor{transblue}\hl{#1}}}

\definecolor{tabblue}{RGB}{31, 119, 180}
\colorlet{tabblue}{tabblue!50}
\newcommand{\tabblue}[1]{{\sethlcolor{tabblue}\hl{#1}}}

\definecolor{tabred}{RGB}{214, 39, 40}
\colorlet{tabred}{tabred!50}
\newcommand{\tabred}[1]{{\sethlcolor{tabred}\hl{#1}}}

\definecolor{tabgray}{RGB}{127, 127, 127}
\colorlet{tabgray}{tabgray!50}
\newcommand{\tabgray}[1]{{\sethlcolor{tabgray}\hl{#1}}}

\setlength{\textfloatsep}{0.12cm}
\setlength{\dbltextfloatsep}{0.12cm}
\setlength{\abovecaptionskip}{0.12cm}
\setlength{\skip\footins}{0.12cm}

\newcolumntype{Y}[1]{>{\centering\arraybackslash}p{#1}}

\let\oldnl\nl
\newcommand{\nonl}{\renewcommand{\nl}{\let\nl\oldnl}}

\newcommand{\vect}[1]{\boldsymbol{#1}}
\newcommand{\mat}[1]{\boldsymbol{\rm #1}}
\newcommand{\matt}[1]{\mathbf{#1}^{\top}}
\newcommand{\matd}[1]{\mathbf{\tilde{#1}}}
\newcommand{\mati}[1]{\mathbf{#1}^{-1}}
\newcommand{\mattt}[1]{\mathbf{\tilde{#1}}^{\top}}

\newcommand\red[1]{\textcolor{red}{#1}}
\newcommand\blue[1]{\textcolor{blue}{#1}}

\newcommand{\nnz}[1]{\texttt{nnz}(#1)}

\newcommand{\method}{\textsc{MultiAir}\xspace}

\newcommand{\smallsection}[1]{\vspace{2mm}{\noindent {\bf{\underline{\smash{#1}}}}}}

\newcommand{\AuthorWithShortEmail}[3]{%
    \author{#1}%
    \begingroup
    \@eadauthor={#2}%
    \ead{#3}%
    \endgroup
}

\newcommand{\myparagraph}[1]{\noindent\textit{\textbf{#1}}}

\begin{abstract}
Air pollution, especially fine particulate matter ($PM_{2.5}$), poses a serious threat to global public health.
Nowcasting (i.e., real-time prediction) is essential to mitigate exposure risks.
However, effectively applying deep learning to $PM_{2.5}$ nowcasting requires addressing several challenges: 
(C1) irregular spatial distribution of ground-based observations, (C2) data imbalance due to the rarity of extreme pollution levels, and (C3) increasing difficulty with longer lead times.

In this paper, we propose \method (\textbf{Multi}modal learning for \textbf{Air} pollution nowcasting), a novel multimodal deep-learning method for $PM_{2.5}$ nowcasting. \method addresses these challenges by: (S1) integrating satellite imagery to complement ground-based observations, (S2) employing learnable normalization to improve extreme-level predictions, and (S3) adopting curriculum learning for stable longer lead-time forecasting.
We empirically show that \method outperforms state-of-the-art baselines, achieving on average 19.9\% and 29.7\% improvements compared to the strongest baselines in regression and classification metrics, respectively.
Our source code and datasets are available at \url{https://github.com/jaewan01/MultiAir}.
\end{abstract}


\section{Introduction}
\label{sec:intro}
$PM_{2.5}$ (i.e., particulate matter with a diameter of 2.5 micrometers or less) is a major air pollutant linked to serious health problems, including acute and chronic respiratory diseases, cardiovascular diseases, and premature mortality \cite{brook2010particulate, southerland2022global}.
Therefore, accurately forecasting $PM_{2.5}$, especially nowcasting (i.e., real-time forecasting), is essential for promptly detecting sudden changes in air quality and supporting timely public health interventions. 
Recent {machine learning}-based approaches, including CNN-LSTM~\cite{yan2021multi}, GCN~\cite{chen2023group}, and Transformer~\cite{liang2023airformer}, have achieved strong performance by capturing spatial-temporal dependencies in $PM_{2.5}$ forecasting.

Despite these advances, several challenges remain in achieving accurate $PM_{2.5}$ nowcasting:
\begin{itemize}[leftmargin=*, itemsep=1pt, topsep=1pt]
    \item \textbf{C1. Irregular spatial distribution of ground-based observations.} 
    Ground-based observations are collected from sensors. Their irregular spatial distribution, however, leads to data sparsity in certain regions, making it challenging to accurately capture spatial patterns.

    \item \textbf{C2. Data imbalance due to the rarity of extreme pollution levels.} The primary goal of $PM_{2.5}$ nowcasting is to predict extreme pollution levels, which pose serious health risks. However, the rarity of such events~\cite{liu2021ultrahigh, yan2021spatial} leads to severe data imbalance (i.e., insufficient training samples) and thus the underestimation of such events~\cite{lu2021estimating, li2017estimating}.

    \item \textbf{C3. Increasing difficulty with longer lead times.} While nowcasting primarily focuses on short lead-time forecasting, slightly longer lead times such as 3-6 hours still fall within this scope. However, longer lead times increase prediction difficulty, requiring machine learning models to learn and capture subtle input signals.
\end{itemize}

In this paper, we propose \method (Multimodal learning for Air pollution nowcasting), a novel {multimodal learning} approach that integrates time-series and image-sequence data for $PM_{2.5}$ nowcasting. 
\method addresses the above challenges (C1–C3) through the following key components:
\begin{itemize}[leftmargin=*, itemsep=1pt, topsep=1pt]

\item\textbf{(S1) Adaptive multimodal fusion}: \method addresses Challenge C1 (i.e., the irregular spatial distribution of ground-based observations) by integrating satellite images as a complementary data source. Rather than simply concatenating multimodal representations, \method employs a specialized decoder to adaptively integrate temporal information from ground-based observations and spatial information from satellite images.

    
    \item \textbf{(S2) Learnable normalization and a specialized loss function}: In response to Challenge C2 (i.e., data imbalance), we employ learnable normalization to mitigate discrepancies in time series data for rare (i.e., extreme) cases, along with an error-adaptive loss function that adaptively adjusts weighting to emphasize high-error cases, which often include underpredicted extreme events.

    \item \textbf{(S3) Curriculum learning and auto-regressive prediction}: In response to Challenge C3 (i.e., increased difficulty with longer lead times), we employ curriculum learning (i.e., progressive training from simpler to more complex tasks) to improve long lead-time prediction, which is a complex task. Additionally, we incorporate auto-regressive prediction to capture temporal dependencies essential for accurate long lead-time prediction.
\end{itemize}

We evaluate \method on a multimodal dataset with AOD (aerosol optical depth) satellite imagery and ground-based observations from South Korea (537 stations) and China (583 stations) over 2021–2023, forecasting 1 to 6 hours ahead.
We show that \method outperforms state-of-the-art methods across various $PM_{2.5}$ levels, achieving on average 19.9\% and 29.7\% improvements compared to the strongest baselines in regression and classification metrics, respectively. 

The rest of the paper is organized as follows. In Section~\ref{sec:related_work}, we review related work. In Section~\ref{sec:problem}, we introduce basic notations used in this paper and define the air pollution nowcasting problem. In Section~\ref{sec:proposed}, we describe our proposed approach, \method. In Section~\ref{sec:experiments}, we provide experimental results. Lastly, in Section~\ref{sec:conclusion}, we provide conclusions.

\section{Related Work}
\label{sec:related_work}
In this section, we discuss prior work relevant to this study.

\subsection{Deep Learning for (Multi-Sensor) Time Series Data}

In time series analysis, modeling the temporal patterns of time series data is crucial.
TimesNet \cite{wu2023timesnet} transforms one-dimensional time series into two-dimensional tensors based on multiple periodicities and captures multi-scale temporal variations through convolution-based operations. 
TimeMixer \cite{wang2023timemixer} is a fully MLP-based time series forecasting model that decomposes and aggregates seasonal and trend components and ensembles multiple predictors. This approach combines multi-scale information for both past extraction and future prediction. 
Multi-sensor time series require modeling not only temporal patterns within each sensor but also spatial dependencies across sensors. $PM2.5$ forecasting is a representative multi-sensor prediction task, as measurements at different stations are spatially correlated.
Prior studies have modeled temporal dependencies using architectures such as BiLSTMs~\cite{liu2020hybrid} and Transformers~\cite{liang2023airformer, zhou2024predicting} while capturing spatial relationships among sensors using CNN-based approaches~\cite{yan2021multi} and graph neural networks (GNNs)~\cite{chen2023group, zhou2024predicting}.

\subsection{Multimodal Forecasting with Time Series and Image Data} 

Multimodal approaches combine time-series and geo-spatial images for forecasting, particularly for weather and air-quality prediction.
One of the key challenges is handling data heterogeneity between grid-based image data and sparsely, irregularly distributed time series data.
For the $PM_{2.5}$ forecasting task, GNN-LSTM~\cite{teng202372} models monitoring stations as graph nodes, defines edges via a distance-based threshold, and assigns edge weights according to wind direction and speed. In addition, aerosol optical depth (AOD) features are incorporated into the LSTM inputs to capture aloft pollution transport. 
CrossViViT~\cite{boussif2023improving} 
processes satellite imagery and time-series data through separate modality encoders and integrates them via cross-transformer layers. It then employs a transformer-based decoder for future sequence prediction. 
ASOC~\cite{ko2022deep} is a classification model for precipitation nowcasting that uses time-series observation data and radar reflectivity images.
Specifically, the model utilizes a pre-trained image-based model, DeepRaNE~\cite{ko2022effective}, to obtain pixel embeddings.
These pixel embeddings are concatenated with the corresponding ground observation data and auxiliary information (e.g., locations and lead times) as input to the LSTM and attention blocks. 
{Our model shares some encoder-level design choices with ASOC; however, our key contributions lie elsewhere, namely in the key components S1-S3 described in Section~\ref{sec:intro}.}


\setlength{\tabcolsep}{4pt} 
\begin{table}[!t]
	\centering
	\caption{\centering Frequently used notations.}
	\label{tab:symbols}
    \resizebox{1.0\columnwidth}{!}{
	\begin{tabular}{cl}
	    \hline
		\toprule
		\textbf{Notation} & \textbf{Description} \\
        \midrule
        $t$ & {\small current time (unit: hours)} \\
        $T_{out}$ & {\small maximum lead time (length of output sequences)} \\
        $T_{t}$ & {\small length of input time series data excluding current time $t$} \\
        $T_{i}$ & {\small length of input image sequence data excluding current time $t$} \\
        $\triangle t$ & {\small lead time which ranges from 1 to $T_{out}$, i.e., $\triangle t\in \left\{1,...,T_{out} \right\}$} \\
        $S_{T}$ & {\small set of ground-based stations in the target region} \\
        $S_{C}$ & {\small set of auxiliary ground-based stations in the context region} \\
        $S$ & {\small set of all ground-based stations, i.e., $S=S_{T}\cup S_{C}$} \\
        $\mat{P}^{(t)}$ & {\small ground-truth $PM_{2.5}$ values at time $t$ from all stations} \\
        $\mat{P}_{s}^{(t)}$ & {\small ground-truth $PM_{2.5}$ value at time $t$ from station $s$} \\
        $\mat{O}^{(t)}$ & {\small observation values except $PM_{2.5}$ at time $t$ from all stations} \\
        $\mat{O}_{s}^{(t)}$ & {\small observation values except $PM_{2.5}$ at time $t$ from station $s$} \\
        $\mat{I}^{(t)}$ & {\small AOD image at time $t$ centered around the target region} \\
        $\mat{I}_{s}^{(t)}$ & {\small AOD value at time $t$ at the pixel corresponding to station $s$} \\       $\mat{\hat{P}}_{s}^{(t+\triangle t)}$ & {\small predicted $PM_{2.5}$ values at time $t+\triangle t$ at station $s$} \\
        $d_t$ & {\small number of observed values in a ground observation sensor} \\
        $d_h$ & {\small number of hidden dimensions used in the proposed model} \\
		\bottomrule
		\hline
	\end{tabular}
    }
\end{table}

\subsection{Data Imbalance Mitigation Techniques}
\label{sec:related:data_imb}
{
Data imbalance often causes machine learning models to underperform on minority classes. For example, in $PM_{2.5}$ nowcasting, the scarcity of extreme pollution events may lead to systematic underestimation of high pollution levels.
}
Learnable normalization \cite{kim2022reversible,fan2023dish}, originally designed to address distribution shifts, alleviates this issue by adaptively rescaling feature representations, thereby enhancing sensitivity to rare events. RevIN \cite{kim2022reversible} normalizes input time series through learnable affine transformations, followed by output denormalization for adaptive prediction. 
Dish-TS \cite{fan2023dish} further accounts for input–output distribution shifts, potentially including changes in rare-event frequency.
Another approach to mitigating data imbalance is to modify loss functions to adjust the relative contributions of training samples, placing greater emphasis on underrepresented rare events. 
Class-balanced loss~\cite{cui2019class} reweights classes based on their effective sample numbers, while focal loss~\cite{ross2017focal} downweights well-classified examples to emphasize difficult-to-classify ones, which may include rare events.
In our work, we introduce a unified strategy blending adaptive normalization with a redesigned form of focal-R loss~\cite{yang2021delving}, a regression variant of focal loss, to better handle extreme pollution cases.
\subsection{Curriculum Learning}
\label{sec:related:curriculum}
Curriculum learning \cite{bengio2009curriculum} is a training strategy inspired by the way humans learn, where simpler tasks are introduced first, followed by more complex ones.
Its primary objective is to build a strong foundation by learning easier patterns before tackling more challenging ones, thereby improving model generalizability and stability.
Curriculum learning has also been applied in multimodal learning. However, while existing methods account for difficulty variations across samples \cite{li2023dynamic} or modalities \cite{zhou2023intra}, we focus on the increasing difficulty associated with longer lead times.

\section{Problem Description}
\label{sec:problem}
In this section, we introduce the problem setting and notation, and then formulate the air pollution nowcasting problem.

\subsection{Problem Settings}
\label{sec:problem_setting}

We consider two spatial domains: the \textit{target region}, where air pollution nowcasting is performed, and the \textit{context region}, which provides contextual information.
Each region contains stations (i.e., sensors) that periodically collect $d_t$ ground-based observation values, including $PM_{2.5}$.
We denote the set of stations in the target and context regions as $S_{T}$ and $S_{C}$, respectively.
In addition to the ground-based station measurements, we incorporate aerosol optical depth (AOD) images collected periodically from a geostationary satellite.
These images are centered on the target region but also capture surrounding areas.
We assume that time series data from the stations and image sequence data from the satellite are collected every hour.

\subsection{Basic Notations}
We introduce commonly used notations, which are listed in Table~\ref{tab:symbols}.
We use $\mat{P}^{(t)}\in \mathbb{R}^{(\lvert S_{T} \cup S_{C} \rvert)}$ as ground-truth $PM_{2.5}$ values at time $t$ from all stations and use $\mat{P}_{s}^{(t)}\in \mathbb{R}$ as $PM_{2.5}$ value at time $t$ from each station $s$.
Then, we use $\mat{O}^{(t)}\in \mathbb{R}^{(\lvert S_{T} \cup S_{C} \rvert)\times (d_t-1)}$ as other observation values at time $t$ from all stations and use $\mat{O}_{s}^{(t)}\in \mathbb{R}^{d_t-1}$ as other observation values at time $t$ from each station $s$.
Lastly, $\mat{I}^{(t)}\in \mathbb{R}^{H\times W}$ denotes the AOD image at time $t$ centered around the target region, where $H$ and $W$ denote the height and the width of the image, respectively, and $\mat{I}_{s}^{(t)}\in \mathbb{R}$ denotes the AOD value at the pixel corresponding to the location of each station $s$ in $\mat{I}^{(t)}$.

\subsection{Air Pollution Nowcasting Problem Definition}
\label{sec:problem_definition}
The goal of air pollution nowcasting in general is to predict future $PM_{2.5}$  values (units: $\mu g/m^{3}$) at the locations of all stations within the target region (defined in Section~\ref{sec:problem_setting}) at short lead times.
In our task, $PM_{2.5}$ values are predicted at one-hour intervals from $t+1$ to $t+T_{out}$, where $t$ is the current time (units: hours) and $T_{out}=6$ (hours) is the maximum lead time.
We denote a lead time by $\triangle t$, i.e., $\triangle t \in \left\{1,...,T_{out} \right\}$.

To predict the future $PM_{2.5}$ values, we use past $PM_{2.5}$ values and other observation values measured at ground-based observation stations (i.e., sensors) in the target and context regions, along with past AOD images collected from a geostationary satellite.
Formally, we define the air pollution nowcasting problem at the current time $t$ as:
\begin{itemize}[leftmargin=*, itemsep=1pt, topsep=1pt]
    \item \textbf{Input:} 
    (1) past $PM_{2.5}$ values $\mat{P}^{(t-T_t)}, ..., \mat{P}^{(t)}$, (2) past other observation values $\mat{O}^{(t-T_{t})}, ..., \mat{O}^{(t)}$, (3) past AOD images $\mat{I}^{(t-T_i)}, ..., \mat{I}^{(t)}$. 
    \item \textbf{Objective:}
    to accurately predict future $PM_{2.5}$ values $(\{\mat{\hat{P}}_{s}^{(t+\triangle t)}\}_{s\in S_T})_{\triangle t=1}^{T_{out}}$ from $t+1$ to $t+T_{out}$ at the locations of all stations in the target region.
\end{itemize}
Here, $T_{t}$ denotes the input length of time series data excluding the current time $t$, and $T_{i}$ denotes the input length of image sequence data excluding $t$.
{Note that our task is regression, while we use both regression and classification metrics for evaluation under varying pollution levels (Section~\ref{sec:exp:setting}).}

\section{Proposed Method} 
\label{sec:proposed}
In this section, we propose \method, a novel multimodal learning approach for $PM_{2.5}$ nowcasting.  
Considering the three challenges in Section~\ref{sec:intro} (i.e., C1-C3), \method is designed to achieve the following goals:
\begin{itemize}[leftmargin=*, itemsep=1pt, topsep=1pt]
    \item \textbf{Fusing complementary data modalities:}
    In response to the irregular spatial distribution  
    of ground-based observation data (i.e., Challenge C1), \method integrates complementary satellite images, especially through specialized encoders (Section~\ref{sec:proposed:encoder}) and decoders (Section~\ref{sec:proposed:decoder}). 
    \item \textbf{Addressing data imbalance for extreme-level prediction:}
    Extreme $PM_{2.5}$ values are rare, posing a challenge for accurate prediction (Challenge C2).
    To address this, we employ a specialized (de)normalization scheme (Sections~\ref{sec:proposed:preprocess} and \ref{sec:proposed:decoder}) and a specialized loss function (Section~\ref{sec:proposed:training}).
    \item \textbf{Taming the difficulty of long-term prediction:}
    To address the increased difficulty with longer lead times (Challenge C3), curriculum learning is employed to train an auto-regressive model (Section~\ref{sec:proposed:decoder}), which captures temporal dependencies useful in long-term prediction  (Section~ \ref{sec:proposed:training}).
\end{itemize}

\begin{figure*}[!t]
    \vspace{-3mm}
    \centering
    \includegraphics[width=0.9\linewidth]{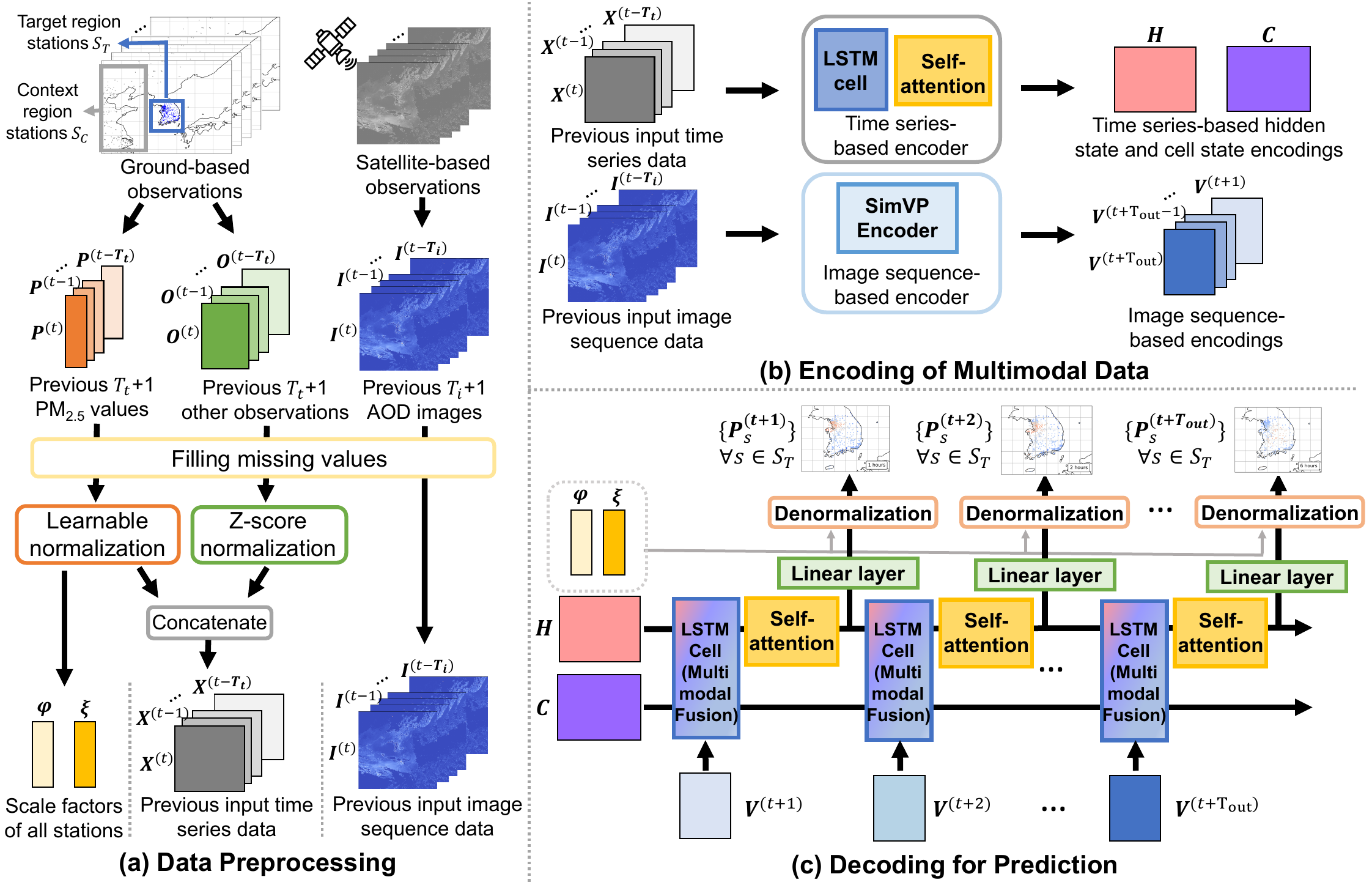} \\
    \vspace{-2mm}
    \caption{{Overview of  \method, which consists of (1) data preprocessing, (2) encoding of multimodal data, and (3) decoding for prediction.}}
    \label{fig:overview}
\end{figure*}

Refer to Figure~\ref{fig:overview} and Algorithm~\ref{alg:overall} for the visual overview and overall process of \method, respectively.
Below, we detail the (1) data preprocessing, (2) encoding, (3) decoding, and (4) training procedures of \method.

\subsection{Data Preprocessing via Learnable Normalization}
\label{sec:proposed:preprocess}

For the time series inputs $(\mat{P}^{(t')})_{t'=t-T_t}^{t}$ and $(\mat{O}^{(t')})_{t'=t-T_t}^{t}$ at time $t$, 
data preprocessing is applied to address data scale-related challenges.\footnote{
For input images (i.e., $(\mat{I}^{(t')})_{t'=t-T_i}^{t}$),
raw AOD values are used without normalization as they are encoded separately from ground-based observation data (see Section~\ref{sec:proposed:encoder}).}
Here, we assume that missing values have already been processed as described in Appendix~\cite{online}.

One challenge stems from the different ranges of observation values. 
For example, $SO_2$ values typically range from 0 to 0.2 (ppm), while $PM_{2.5}$ values typically range from 0 to 150 ($\mu g/m^3$).
Since such disparities can hinder the effective use of smaller-scale values during model training, we apply
Z-score normalization 
to all non-$PM_{2.5}$ observations:
\\[-4mm]
\begin{equation}\label{eq:z_norm}
\mat{ \widetilde{O}}_{s}^{(t')}=(\mat{O}_{s}^{(t')}-\boldsymbol{\mu})/\boldsymbol{\sigma},
\end{equation}
\\[-6mm]
 where station $s\in S_T\cup S_C $; time $t'\in  \left\{ t-T_t,...,t \right\}$; and $\boldsymbol{\mu}\in \mathbb{R}^{d_t-1}$ and $\boldsymbol{\sigma}\in \mathbb{R}^{d_t-1}$ denote the means and standard deviations of observation values, computed across all ground-based stations {over the entire period in the training data}. 

 \SetInd{0.1em}{0.5em}
\begin{algorithm}[t]
    \DontPrintSemicolon
    \small
    \caption{Inference step of \method $f_{\Phi, \psi}$}
    \label{alg:overall}
    \KwIn{
    (1) Current time $t$,
    (2) Maximum lead time $T_{\text{out}}$, \\
    (3) Previous snapshots of $PM_{2.5}$ values $(\mat{P}^{(t')})_{t'=t-T_t}^{t}$, \\
    (4) Previous snapshots of other observations $(\mat{O}^{(t')})_{t'=t-T_t}^{t}$, \\
    (5) Previous AOD images $(\mat{I}^{(t')})_{t'=t-T_i}^{t}$
    }
    \KwOut{
    Predicted $PM_{2.5}$ values $(\{\hat{\mat{P}}_s^{(t+\Delta t)}\}_{s \in S_T})_{\Delta t=1}^{T_{\text{out}}}$
    at all stations in the target region from $t+1$ to $t+T_{\text{out}}$
    }
    \ForEach{$s \in S_T \cup S_C$}{
        $\boldsymbol{\varphi}_{s}, \boldsymbol{\xi}_{s} \gets f_{\theta}([\mat{P}_s^{(t-T_t)} \Vert \cdots \Vert \mat{P}_s^{(t)}])$\;
    }
    
    \For{$t' \gets t-T_t$ \textbf{to} $t$}{
        $\mat{X}^{(t')} \gets \texttt{PREPROCESS}(\mat{P}^{(t')}, \mat{O}^{(t')}, \{\boldsymbol{\varphi}_{s}\}_{s \in S_T \cup S_C}, \{\boldsymbol{\xi}_{s}\}_{s \in S_T \cup S_C})$}
    \mbox{$\mat{H}, \mat{C} \gets \texttt{ENC}_{\texttt{T}}((\mat{X}^{(t')})_{t'=t-T_t}^{t})$ \tcp*[h]{Time-series encoder}}\\
    $(\mat{V}^{(t+\Delta t)})_{\Delta t=1}^{T_{\text{out}}} \gets \texttt{ENC}_{\texttt{I}}(t, T_{\text{out}}, (\mat{I}^{(t')})_{t'=t-T_i}^{t})$ \tcp*[h]{Image-sequence encoder}\;
    
    $(\{\hat{\mat{P}}_s^{(t+\Delta t)}\}_{s \in S_T})_{\Delta t=1}^{T_{\text{out}}}$ $\gets$ $\texttt{DEC}(t, T_{\text{out}}, \mat{H}, \mat{C}, (\mat{V}^{(t+\Delta t)})_{\Delta t=1}^{T_{\text{out}}}, \{\boldsymbol{\varphi}_{s}\}_{s \in S_T}, \{\boldsymbol{\xi}_{s}\}_{s \in S_T})$ \\ \tcp*[h]{Multimodal decoder for prediction}\;
    
    \Return $(\{\hat{\mat{P}}_s^{(t+\Delta t)}\}_{s \in S_T})_{\Delta t=1}^{T_{\text{out}}}$\;
\end{algorithm}

Another complex challenge is 
data imbalance due to the rarity of extreme pollution levels (Challenge C2 in Section~\ref{sec:intro}).
To address this, 
for input $PM_{2.5}$ values, we employ learnable normalization (discussed in Section~\ref{sec:related:data_imb}).
The key idea is to model scale information separately, allowing for scale-insensitive predictions. This improves prediction accuracy across various scales, including rare extreme $PM_{2.5}$ levels.
Specifically, input $PM_{2.5}$ values are normalized as follows:
\\[-4mm]
\begin{equation}\label{eq:learn_norm}
\mat{ \widetilde{P}}_{s}^{(t')}=(\mat{P}_{s}^{(t')}-\boldsymbol{\varphi}_{s})/{(\sqrt{\boldsymbol{\xi}_{s}^2+\epsilon})}.
\end{equation}
\\[-6mm]
Here, station $s\in S_T\cup S_C $; time $t'\in  \left\{ t-T_t,...,t \right\}$; {$\epsilon>0$ is a small fixed constant
introduced for numerical stability;} and $\boldsymbol{\varphi}_{s}\in\mathbb{R}$ and $ \boldsymbol{\xi}_{s}\in\mathbb{R}$ are scale coefficients computed using input $PM_{2.5}$ values from the station $s$ as follows:
\\[-4mm]
\begin{equation}\label{eq:conet}
\boldsymbol{\varphi}_{s},\boldsymbol{\xi}_{s}= f_{\theta}([\mat{P}_{s}^{(t-T_t)}\Vert ...\Vert \mat{P}_{s}^{(t)} ]),
\end{equation}
\\[-6mm]
where $f_{\theta}$ is a learnable function, such as a linear mapping.
The scale coefficients $\boldsymbol{\varphi}_{s}$ and $\boldsymbol{\xi}_{s}$ are expected to be learned to represent the overall scale and fluctuation scale of input $PM_{2.5}$ values from station $s$, respectively.
Note that the scale coefficients are stored for use in the denormalization of predicted $PM_{2.5}$ values in Section~\ref{sec:proposed:decoder}.

After normalization,
the final input time series data from each station $s\in S_T\cup S_C$ at time $t$ is obtained as follows:
\\[-4mm]
\begin{equation}\label{eq:inputconcat}
\mat{X}_{s}^{(t')}= [\mat{ \widetilde{P}}_{s}^{(t')}\Vert \mat{ \widetilde{O}}_{s}^{(t')}\Vert \boldsymbol{m}_{s}^{(t')} ],
\end{equation}
\\[-6mm]
where we concatenate (1) the normalized $PM_{2.5}$ value, (2) the normalized other observation values, and (3) the missing value indicator vector $\boldsymbol{m}_s^{(t')}\in\{0,1\}^{d_t}$ (see Appendix~\cite{online} for details of $\boldsymbol{m}_s^{(t')}$).
These preprocessed time series inputs 
$(\mat{X}^{(t')} )_{t'=t-T_t}^{t}$
are used for the next encoding step, together with the input AOD images $( \mat{I}^{(t')})_{t'=t-T_i}^{t}$.

\myparagraph{Complexity analysis.} This data processing step takes $O(\lvert S \rvert \cdot T_t \cdot d_t)$ time by linearly scanning every station across the past $T_t$ time steps and $d_t$ features to apply the learnable normalization.

\subsection{Encoding of Multimodal Data}
\label{sec:proposed:encoder}
In this section, we introduce two specialized encoders in \method, designed to process input time series data (i.e., ground-based observations) and image sequence data (i.e., AOD images from a satellite), both obtained from the preprocessing step.

\begin{algorithm}[t]
    \DontPrintSemicolon
    \small
    \caption{Time-series encoder $\texttt{ENC}_\texttt{T}$} 
    \label{alg:ts_enc}
    \KwIn{
        Previous time series values from all stations $(\mat{X}^{(t')} )^{t}_{t'=t-T_t}$
    }
    \KwOut{
        Time series-based hidden state encodings $\mat{H}$ and cell state encodings $\mat{C}$ at all stations
    }
    $\mat{H} \gets \{ \emptyset \}_{s\in S_{T}\cup S_{C}}$ \tcp*{Initial hidden state}
    $\mat{C} \gets \{ \emptyset \}_{s\in S_{T}\cup S_{C}}$ \tcp*{Initial cell state}
    
    \For{$t' \gets t-T_t$ \textbf{to} $t$}{
        \ForEach{$s\in S_T\cup S_C$}{
            \mbox{$\hat{\mat{X}}_{s}^{(t')} \gets [\mat{X}_s^{(t')} \Vert \texttt{PE}(s_{x})\Vert \texttt{PE}(s_{y}) \Vert \texttt{PE}(t'_{m})\Vert \texttt{PE}(t'_{d})\Vert \texttt{PE}(t'_{h})]$}\\
            $\mat{H}_s, \mat{C}_s \gets \texttt{LSTM}_\texttt{E}(\mat{\hat{X}}_s^{(t')}, \mat{H}_s, \mat{C}_s)$
        }
        $\{\mat{H}_s\}_{s\in S_T\cup S_C} \gets \texttt{MHA}(\{\mat{H}_s\}_{s\in S_T\cup S_C})$\;
    }
    \Return $\mat{H}, \mat{C}$\;
\end{algorithm}

\subsubsection{Time-series encoder (Algorithm~\ref{alg:ts_enc})}
\label{sec:proposed:encoder:time}
The first encoder is designed to capture temporal and spatial dynamics of the input time series data $(\mat{X}^{(t')})_{t'=t-T_t}^{t}$, i.e., ground-based observations from multiple stations.
To achieve this, we integrate an RNN-based model (spec., LSTM), which captures temporal dependencies, and a self-attention mechanism, which captures spatial dependencies between observation stations.

Specifically, for each station $s\in S_T\cup S_C$, the time series-based hidden state encoding vector $\mat{H}_s\in \mathbb{R}^{d_h}$ and the time series-based cell state encoding vector $\mat{C}_s\in \mathbb{R}^{d_h}$ are initialized, where $d_h$ denotes the dimension of the encodings. 
Then, the time-series encoder sequentially updates these encodings by alternating (1) the LSTM cell and (2) the self-attention block, as outlined in Algorithm~\ref{alg:ts_enc}.
\begin{itemize}[leftmargin=*, itemsep=1pt, topsep=1pt]
\item \textbf{LSTM cell for temporal dependencies}:
In addition to
the input time series data $(\mat{X}_s^{(t')})_{t'=t-T_t}^{t}$,
we incorporate auxiliary information on the location of each station $s$ and time $t'$ as extra input to the LSTM cell~\cite{6795963}, denoted as $\texttt{LSTM}_\texttt{E}$.
Specifically, at each time step $t'\in \{t-T_t,\dots,t\}$, the input from the station $s$ to $\texttt{LSTM}_\texttt{E}$ is:
\\[-3mm]
\begin{equation}\label{eq:timeinput}
\resizebox{0.9\linewidth}{!}{$
\hat{\mat{X}}_{s}^{(t')} = [\mat{X}_s^{(t')} \Vert \texttt{PE}(s_{x})\Vert \texttt{PE}(s_{y}) \Vert \texttt{PE}(t'_{m})\Vert \texttt{PE}(t'_{d})\Vert \texttt{PE}(t'_{h})],
$}
\end{equation}
\\[-6mm]
where $\texttt{PE}(*)\in \mathbb{R}^{d_p}$ is a sinusoidal encoding vector from the original Transformer~\cite{vaswani2017attention}, with a dimension $d_p$; $s_{x}$ and $s_{y}$ denote global location information of station $s$ ($s_{x}$: longitude, $s_{y}$: latitude); and $t'_m$, $t'_d$, and $t'_h$ denote the global temporal information ($t'_m$: month, $t'_d$: day, $t'_h$: hour) of $t'$. 
Using the input $\hat{\mat{X}}_{s}^{(t')}$, $\texttt{LSTM}_\texttt{E}$ updates the hidden and cell state encodings for each station $s$ at $t'$, i.e., 
\\[-4mm]
\begin{equation}
\mat{H}_s, \mat{C}_s \gets \texttt{LSTM}_\texttt{E}(\mat{\hat{X}}_s^{(t')}, \mat{H}_s, \mat{C}_s). 
\end{equation}
\\[-6mm]
\vspace{-3mm}
\item \textbf{Self-attention block for spatial dependencies}: Then, we further update the state encodings for each station, considering
the spatial dependencies between observation stations.
To this end, we compute self-attention among the hidden state encodings $\{\mat{H}_s\}_{s\in S_T\cup S_C}$ using the multi-head self-attention block~\cite{vaswani2017attention}, denoted as $\texttt{MHA}$, 
incorporating information from relevant stations, i.e., 
\\[-4mm]
\begin{equation}
\{\mat{H}_s\}_{s\in S_T\cup S_C}\gets\texttt{MHA}(\{\mat{H}_s\}_{s\in S_T\cup S_C}),
\end{equation}
\\[-6mm]
where $\{\mat{H}_s\}_{s\in S_T\cup S_C}$ serves as the key, query, and value input for $\texttt{MHA}$. 
\end{itemize}
The time-series encoder alternates the LSTM cell and self-attention module iteratively for the length of the input time series (i.e., $T_t+1$ times).
Lastly, it produces the final hidden-state encodings and cell-state encodings for all stations, denoted as $\mat{H}$ and $\mat{C}$, respectively.
The detailed process of the time-series encoder is described in Algorithm~\ref{alg:ts_enc}.

\myparagraph{\textbf{Complexity analysis.}}
For the time-series encoder, each of the $T_t$ time steps involves an LSTM update with a computational cost of $O(\lvert S \rvert \cdot {d_h}^2)$, followed by a full-station self-attention operation with a cost of $O(\lvert S \rvert \cdot {d_h}^{2}+{\lvert S \rvert}^2 \cdot d_h)$. Hence, the total time complexity of the time-series encoder is $O(T_t\cdot(\lvert S \rvert \cdot {d_h}^{2}+{\lvert S \rvert}^2 \cdot d_h))$.

\begin{algorithm}[t]
    \DontPrintSemicolon
    \small
    \caption{Image-sequence encoder $\texttt{ENC}_\texttt{I}$}
    \label{alg:img_enc}
    \KwIn{
        (1) Current time $t$,
        (2) Maximum lead time $T_{out}$, \\ 
        (3) Previous AOD image sequence $(\mat{I}^{(t')} )^{t}_{t'=t-T_i}$ \\
    }
    \KwOut{
        Image-sequence encodings at all stations $(\mat{V}^{(t+\triangle t)})_{\triangle t=1}^{T_{out}}$
    }
    $(\hat{\mat{I}}^{(t+\triangle t)})_{\triangle t=1}^{T_{out}} \gets f_{\psi}([\mat{I}^{(t-T_i)}\Vert ... \Vert \mat{I}^{(t)}])$ 
    
    \For{$\triangle t \gets 1$ \textbf{to} $T_{out}$}{
        $\mat{V}^{(t+\triangle t)} \gets \{ \emptyset \}_{s \in S_{T} \cup S_{C}}$\;
        $\mu_{I}^{(t+\triangle t)} \gets \sum_{s \in S_T \cup S_C} \mat{\hat{I}}_{s}^{(t+\triangle t)} / \lvert S_T \cup S_C \rvert$\;
        $(\sigma_{I}^{(t+\triangle t)})^2 \gets \sum_{s \in S_T \cup S_C} \left(\mat{\hat{I}}_{s}^{(t+\triangle t)} - \mu_{I}^{(t+\triangle t)}\right)^2 / \lvert S_T \cup S_C \rvert$\;
        
        \ForEach{$s \in S_T \cup S_C$}{
            $\mat{V}_{s}^{(t+\triangle t)} \gets [\mat{I}_{s}^{(t-T_i)} \Vert ... \Vert \mat{I}_{s}^{(t)} \Vert \mat{\hat{I}}_{s}^{(t+\triangle t)} \Vert \mu_{I}^{(t+\triangle t)} \Vert (\sigma_{I}^{(t+\triangle t)})^2]$\;
        }
    }
    \Return $(\mat{V}^{(t+\triangle t)})_{\triangle t=1}^{T_{out}}$\;
\end{algorithm}

\subsubsection{Image-sequence encoder (Algorithm~\ref{alg:img_enc})}
\label{sec:proposed:encoder:image}
The image-sequence encoder is designed to capture spatiotemporal characteristics of the input image sequence data. 
To accomplish this, we leverage a video-prediction model $f_{\psi}$, specifically SimVP~\cite{gao2022simvp}, which is both effective and computationally efficient for this task. Prior to use, we pre-train $f_{\psi}$ to predict future AOD image sequences, as described in Section~\ref{sec:proposed:training}. 

Specifically, at the current time $t$, the input AOD image sequence $(\mat{I}^{(t')})_{t'=t-T_i}^{t}$ is fed into the video prediction model $f_{\psi}$ to predict the future AOD image sequence $( \mat{\hat{I}}^{(t+\triangle t)})_{\triangle t=1}^{T_{out}}$ from $t+1$ to $t+T_{out}$.
Then, 
we construct the image-sequence encoding vector $\mat{V}_s^{(t+\triangle t)}\in \mathbb{R}^{T_i+4}$ for each future time $t+\triangle t$ and each station $s$ by concatenating 
(1) \textbf{AOD prediction:} the predicted AOD value $\mat{\hat{I}}_s^{(t+\triangle t)}$ at the pixel corresponding to the station $s$ from the predicted AOD image at $t+\triangle t$,
(2) \textbf{temporal context:} the previous AOD values $\mat{I}_s^{(t-T_i)},\dots,\mat{I}_s^{(t)}$ from the pixel corresponding to the location of the station $s$ in the input AOD image sequence, and
(3) \textbf{spatial context:} mean $\mu_I^{(t+\triangle t)}$ and variance $(\sigma_I^{(t+\triangle t)})^2$ of the AOD values across all pixels corresponding to any station from the predicted AOD image at $t+\triangle t$.
We denote the image sequence-based encoding vectors for all stations at all lead times as $(\mat{V}^{(t+\triangle t)})_{\triangle t=1}^{T_{out}}$.
The details of the image-sequence encoder are provided in Algorithm~\ref{alg:img_enc}.

Note that these image-sequence encodings complement time-series encodings. Specifically, they capture temporal and spatial contextual information that time series from
irregularly-located observation stations alone cannot effectively provide (see Challenge C1 in Section~\ref{sec:intro}).

\myparagraph{Complexity analysis.}
The image-sequence encoder takes $O(H\cdot W (T_i + T_{out}))$ time for applying a CNN to $T_i$ input frames and $T_{out}$ predicted frames, where each frame consists of an $H\times W$ map, and an additional operation for per-station pixel extraction and statistical calculation with a cost of $O(\lvert S \rvert \cdot T_i \cdot T_{out})$.~\footnote{
Note that architecture-specific constant terms, such as the number of encoder/decoder stacks, the number of translator modules, and the convolution-kernel sizes, are omitted for clarity.}
As a result, the total complexity of the image-sequence encoder is $O(H\cdot W (T_i + T_{out})+ \lvert S \rvert \cdot T_i \cdot T_{out})$.

\subsection{Multimodal Decoding for Prediction (Algorithm~\ref{alg:dec})}
\label{sec:proposed:decoder}

In the decoding step, \method produces final $PM_{2.5}$ predictions (i.e., $\hat{\mat{P}}_s^{(t+\triangle t)}$ for each station $s$ and lead time $\triangle t$) based on
time-series encodings $\mat{H}$ and $\mat{C}$ (Section~\ref{sec:proposed:encoder:time}) from ground-based observation data and image-sequence encodings $(\mat{V}^{(t+\triangle t)})_{\triangle t=1}^{T_{out}}$ (Section~\ref{sec:proposed:encoder:image}) from satellite image data, which are complementary.
To effectively decode these multimodal encodings, especially by addressing Challenges C1–C3 (Section~\ref{sec:intro}), we employ a specialized auto-regressive structure and a learnable denormalization scheme.

\subsubsection{{Recurrent} Auto-regressive structure with multimodal fusion}
The proposed decoder has an auto-regressive structure composed of the LSTM cell \cite{6795963}, denoted as $\texttt{LSTM}_{\texttt{D}}$, and 
the multi-head self-attention module \cite{vaswani2017attention} $\texttt{MHA}$ defined in \ref{sec:proposed:encoder:time}.\footnote{{Here, auto-regressive decoding refers to the recursive propagation of the decoder’s hidden and cell states across lead times, rather than the direct feedback of predicted $PM_{2.5}$ values.}}
These components capture temporal and spatial dependencies, respectively, to enhance prediction accuracy. Refer to Figure~\ref{fig:overview} for a visual description of the decoder.

Instead of relying on general multimodal fusion methods (e.g., MLPs with concatenated multimodal embeddings), \method achieves adaptive multimodal fusion through the gating mechanism of an LSTM.
The forget gate filters out temporal patterns in ground-based time-series data, while the input gate selectively incorporates new spatial information from satellite images. 
Through this dynamic balancing, \method can preserve trends of time-series data while flexibly capturing sudden spatial variations.

Specifically, for the first lead time, the hidden state of the LSTM cell is initialized with the time series-based hidden state encodings $\mat{H}$, and the cell state is initialized with the time series-based cell state encodings $\mat{C}$. 
Then, $\texttt{LSTM}_\texttt{D}$ updates the hidden and cell state encodings $\mat{H}_s, \mat{C}_s$ using the image-sequence encoding at the first lead time $\mat{V}_s^{(t+1)}$ as input for each station $s\in S_T \cup S_C$, i.e.,
\\[-4mm]
\begin{equation}
\mat{H}_s, \mat{C}_s = \texttt{LSTM}_\texttt{D}(\mat{V}_s^{(t+\triangle t)}, \mat{H}_s, \mat{C}_s).
\end{equation}
\\[-6mm]
Note that, here, the encodings from multiple modalities are finally fused.
After that, the hidden state encodings $\mat{H}_s$ are further refined through $\texttt{MHA}$, incorporating information from other stations, as follows:
\\[-4mm]
\begin{equation}
\{\mat{H}_s\}_{s \in S_T \cup S_C} = \texttt{MHA}(\{\mat{H}_s\}_{s \in S_T \cup S_C}),
\end{equation}
\\[-6mm]
where $\{\mat{H}_s\}_{s\in S_T\cup S_C}$ serves as the key, query, and value input for $\texttt{MHA}$.
Lastly, the updated hidden state encodings $\mat{H}$ and cell state encodings $\mat{C}$ are fed back into $\texttt{LSTM}_\texttt{D}$ for the next lead time, and the above process is repeated with the image-sequence encodings $(\mat{V}^{(t+\triangle t)})_{\triangle t=2}^{T_{out}}$ serving as inputs for subsequent lead times,  as illustrated in Figure~\ref{fig:overview}.

This auto-regressive structure enhances prediction accuracy for longer lead times by capturing temporal dependencies. Thus,
combined with multimodal fusion, it helps address Challenges C1 and C3 in Section~\ref{sec:intro}.

\subsubsection{Final prediction with learnable denormalization}
In the proposed decoder, for each lead time, the updated hidden state encoding $\mat{H}_s$ for each station $s$ within the target region is fed into a linear layer to produce initial $PM_{2.5}$ predictions.
This linear layer, parameterized by the weight matrix $\mat{W}$ and the bias vector $\boldsymbol{b}$, is shared across all stations and lead times.

These initial $PM_{2.5}$ predictions are denormalized to produce final predictions. As the inverse process of learnable normalization (see Section~\ref{sec:proposed:preprocess}), denormalization here restores scale information, which was separately modeled during normalization.
To this end, we leverage
the overall scale coefficient $\boldsymbol{\varphi}_s$ and fluctuation scale coefficient $\boldsymbol{\xi}_s$, which were derived for each station $s$ during normalization.

Using both, for each lead time $\triangle t$ and each station $s \in S_T$, the final prediction of $PM_{2.5}$ value is obtained as follows:
\\[-3mm]
\begin{equation}
\hat{\mat{P}}_s^{(t+\triangle t)} \gets (\mat{W}\mat{H}_s + \boldsymbol{b}) {(\sqrt{\boldsymbol{\xi}_{s}^2+\epsilon})} + \boldsymbol{\varphi}_s,
\end{equation}
\\[-6mm]
where $\mat{H}_s$ is the updated hidden state encoding corresponding to time $t+\triangle t$.
More details about the decoding process are provided in Algorithm~\ref{alg:dec}.

Note again that learnable denormalization, along with learnable normalization (Section~\ref{sec:proposed:preprocess}), enables separate modeling of scale information, allowing for scale-insensitive predictions. This enhances accuracy across different scales, including extreme $PM_{2.5}$ levels, which are often rare in training data.

\myparagraph{Complexity analysis.}
The multimodal decoder operates over $T_{\text{out}}$ auto-regressive steps.
At each step, it performs (1) an LSTM with $O(\lvert S \rvert \cdot {d_{h}^2})$ time, (2) a full-station self-attention with $O(\lvert S \rvert  ^2 \cdot d_h + \lvert S \rvert \cdot {d_{h}^2})$ time, and (3) a linear projection followed by the denormalization over all target stations with $O(\lvert S_T \rvert \cdot d_h$) time.
Thus, the total time complexity is $O(T_{out}(\lvert S \rvert ^2 \cdot d_h + \lvert S \rvert \cdot {d_{h}^2}))$.

\begin{algorithm}[t]
\DontPrintSemicolon
\caption{Multimodal decoder $\texttt{DEC}$}
\label{alg:dec}
\small
\KwIn{
    (1) Current time $t$, (2) Maximum lead time $T_{out}$, \\
    (3) Image-sequence encodings $\{\mat{V}^{(t+\triangle t)}\}_{\triangle t=1}^{T_{out}}$ at all stations, \\
    (4) Time series-based hidden state encodings $\mat{H}$, \\ (5) Time series-based cell state encodings $\mat{C}$, \\
    (6) Overall scale coefficients $\{\boldsymbol{\varphi}_{s}\}_{s\in S_T}$, \\
    (7) Fluctuation scale coefficients $\{\boldsymbol{\xi}_{s}\}_{s\in S_T}$
}
\KwOut{
    Predicted $PM_{2.5}$ values $(\{\hat{\mat{P}}_s^{(t+\triangle t)}\}_{s \in S_T})_{\triangle t=1}^{T_{out}}$ at all stations in the target region
}
\For{$\triangle t \gets 1$ \textbf{to} $T_{out}$}{
    \ForEach{$s \in S_T \cup S_C$}{
        $\mat{H}_s, \mat{C}_s \gets \texttt{LSTM}_\texttt{D}(\mat{V}_s^{(t+\triangle t)}, \mat{H}_s, \mat{C}_s)$\;
    }
    $\{\mat{H}_s\}_{s \in S_T \cup S_C} \gets \texttt{MHA}(\{\mat{H}_s\}_{s \in S_T \cup S_C})$\;
    \ForEach{$s \in S_T$}{
        $\hat{\mat{P}}_s^{(t+\triangle t)} \gets (\mat{W}\mat{H}_s + \boldsymbol{b}) {(\sqrt{\boldsymbol{\xi}_{s}^2+\epsilon})} + \boldsymbol{\varphi}_s$\;
    }
}
\Return $(\{\hat{\mat{P}}_s^{(t+\triangle t)}\}_{s \in S_T})_{\triangle t=1}^{T_{out}}$\;
\end{algorithm}
\begin{algorithm}[t]
\DontPrintSemicolon
\caption{Training process of \method}
\label{alg:training}
\small
\KwIn{
    (1) Training time set $\mathbb{T}$, \\
    (2) Maximum number of training epochs $E_{max}$, \\ 
    (3) Training $PM_{2.5}$ data $\{\mat{P}^{(t')}\}_{t'=T_{min}}^{T_{max}}$, \\
    (4) Training air quality data $\{\mat{O}^{(t')}\}_{t'=T_{min}}^{T_{max}}$, \\
    (5) Training AOD images $\{\mat{I}^{(t')}\}_{t'=T_{min}}^{T_{max}}$, \\
    (6) Learnable model parameters $\Phi$ (i.e., $\theta, \mat{W}, \boldsymbol{b}$, and parameters of $\texttt{LSTM}_\texttt{E}$, $\texttt{LSTM}_\texttt{D}$, $\texttt{MHA}$), \\
    (7) Video-prediction model parameters $\psi$
}
\KwOut{Trained model parameters $\Phi$, video-prediction model parameters $\psi$}
\tcc{Stage 1: Pretraining video-prediction model parameters $\psi$}
\For{$epoch \gets 1$ \textbf{to} $E_{max}$}{
    $\mathcal{L}(\psi) \gets 0$\;
    \ForEach{$t \in \mathbb{T}$}{
        $(\hat{\mat{I}}^{(t+\triangle t)})_{\triangle t=1}^{T_{out}} \gets f_{\psi}([\mat{I}^{(t-T_i)} \Vert ... \Vert \mat{I}^{(t)}])$\;
        \For{$\triangle t \gets 1$ \textbf{to} $T_{out}$}{
            $\mathcal{L}(\psi) \gets \mathcal{L}(\psi) + \mathcal{L}_{\texttt{MSE}}(\mat{I}^{(t+\triangle t)}, \hat{\mat{I}}^{(t+\triangle t)})$\;
        }
    }
    $\psi \gets \psi - \eta \triangledown \mathcal{L}(\psi)$\;
}
Freeze $\psi$ during the curriculum-learning stage;

\tcc{Stage 2: Time-ordered curriculum learning for model parameters $\Phi$}

\For{$T_c \gets 1$ \textbf{to} $T_{out}$}{
    \For{$epoch \gets 1$ \textbf{to} $E_{max}$}{
        $\mathcal{L}(\Phi) \gets 0$\;
        \ForEach{$t \in \mathbb{T}$}{
            $(\{\hat{\mat{P}}_s^{(t+\triangle t)}\}_{s \in S_T})_{\triangle t=1}^{T_c} \gets 
            f_{\Phi,\psi}(t, T_c, (\mat{P}^{(t')})^{t}_{t'=t-T_t}, (\mat{O}^{(t')})^{t}_{t'=t-T_t}, (\mat{I}^{(t')})^{t}_{t'=t-T_i})$\;
            \For{$\triangle t \gets 1$ \textbf{to} $T_c$}{
                \ForEach{$s \in S_T$}{
                    $\mathcal{L}(\Phi) \gets \mathcal{L}(\Phi) + \mathcal{L}_{\texttt{focal}}(\mat{P}_s^{(t+\triangle t)}, \hat{\mat{P}}_s^{(t+\triangle t)})$\;
                }
            }
        }
        $\Phi \gets \Phi - \eta \triangledown \mathcal{L}(\Phi)$\;
    }
}
\Return $\Phi, \psi$\;
\end{algorithm}

\subsection{Training Process with Curriculum Learning (Algorithm~\ref{alg:training})}
\label{sec:proposed:training}

In this subsection, we present our novel training strategy for training learnable parameters in \method,
with a focus on (1) pre-training, (2) curriculum learning, and (3) {error-adaptive loss.} 
Note that the training dataset over the training time set $\mathbb{T}$ consists of (1) $PM_{2.5}$ time series data $\{\mat{P}^{(t')}\}_{t'=T_{min}}^{T_{max}}$, (2) other observation time series data $\{\mat{O}^{(t')}\}_{t'=T_{min}}^{T_{max}}$, and (3) training AOD image sequence data $\{\mat{I}^{(t')}\}_{t'=T_{min}}^{T_{max}}$, where $T_{min}=\min(\mathbb{T})-\max(T_{i},T_{t})$ and $T_{max}=\max(\mathbb{T})+T_{out}$. 

\subsubsection{Pre-training of the video-prediction model}

The first training step is to pre-train the video-prediction model $f_{\psi}$, which forms the image-sequence encoder of \method (Section~\ref{sec:proposed:encoder:image}), to enhance its ability to capture spatiotemporal information.
As the pretext task, we use
the task of predicting future AOD images.
Specifically, given the input image sequence $(\mat{I}^{t'})_{t'=t-T_{i}}^{t}$ at time $t$, $f_{\psi}$ predicts the future sequence $(\hat{\mat{I}}^{(t+\triangle t)})_{\triangle t=1}^{T_{out}}$ from $t+1$ to $t+T_{out}$.
Then, the mean squared error (MSE) between the ground-truth image sequences  $(\mat{I}^{(t+\triangle t)})_{\triangle t=1}^{T_{out}}$ and the predicted image sequences  $(\hat{\mat{I}}^{(t+\triangle t)})_{\triangle t=1}^{T_{out}}$
over all time steps $t$'s in the training set
is used as the loss function, denoted as $\mathcal{L}_{\texttt{MSE}}$. 

\subsubsection{Curriculum learning for longer lead times} 
\label{sec:proposed:training:curriculum}
As highlighted in Challenge C3 in Section~\ref{sec:intro}, the difficulty of $PM_{2.5}$ prediction increases significantly with longer lead times.
To address this, we progressively enhance the capability of \method by first training it for short lead times and gradually increasing lead times, following the curriculum learning paradigm (see Section~\ref{sec:related:curriculum}).
This approach helps improve the stability of \method in predictions for longer lead times. 

Specifically, after pretraining the video-prediction model, curriculum learning is applied to train the learnable parameters of \method (e.g., $\theta, \mat{W}, \boldsymbol{b}$, parameters of $\texttt{LSTM}_\texttt{E}$, $\texttt{LSTM}_\texttt{D}$, $\texttt{MHA}$). 
At each curriculum stage $T_c$, 
which starts from 1 and increases up to $T_{out}$,
\method is trained to predict $PM_{2.5}$ values from time $t+1$ to $t+T_c$ at all stations in the target region at every time $t$ in the training set,
and to this end, a specialized loss function described in Section~\ref{sec:proposed:training:loss} is employed.
Once training for each stage $T_c$ is completed, $T_c$ is incremented by one, and the parameters of \method are further updated to handle the increased difficulty of longer lead times in the same manner.
The overall procedure is provided in Algorithm~\ref{alg:training}.


\subsubsection{{Error-adaptive loss for extreme level prediction}}
\label{sec:proposed:training:loss}

As stated in Challenge C2 in Section~\ref{sec:intro}, the rarity of extreme $PM_{2.5}$ levels in the training set makes their accurate prediction challenging.
To address this, we design a weighted loss function that assigns larger weights to {high-error cases, which include} such rare cases, adapting focal loss and its variants discussed in Section~\ref{sec:related:data_imb}.\footnote{
{Eq.~\eqref{eq:focalloss} is inspired by focal-R loss, but the weight is zero at zero residual and approaches one as the residual magnitude increases.} The focal-R loss is defined as $[\sigma(\beta \lvert \mat{P}_s^{(t+\triangle t)}-\mat{\hat{P}}_s^{(t+\triangle t)}\rvert)]^{\gamma}\lvert \mat{P}_s^{(t+\triangle t)}-\mat{\hat{P}}_s^{(t+\triangle t)}\rvert$.}


Specifically, the loss function
is defined for each station $s$, current time $t$, and lead time $\triangle t$ based on the predicted and ground-truth $PM_{2.5}$ values, $\mat{\hat{P}}_s^{(t+\triangle t)}$ and $\mat{P}_s^{(t+\triangle t)}$, as follows:
\\[-3mm]
\begin{equation}\label{eq:focalloss}
\resizebox{0.85\linewidth}{!}{$
\begin{aligned}
&\mathcal{L}_{\texttt{focal}}(\mat{P}_s^{(t+\triangle t)},\hat{\mat{P}}_s^{(t+\triangle t)})=\\ 
&(2\sigma((\beta \lvert \mat{P}_s^{(t+\triangle t)}-\mat{\hat{P}}_s^{(t+\triangle t)}\rvert)^{\gamma})-1)\lvert \mat{P}_s^{(t+\triangle t)}-\mat{\hat{P}}_s^{(t+\triangle t)}\rvert,
\end{aligned}
$}
\end{equation}
\\[-3mm]
where $\sigma$ is a sigmoid function; and $\beta$ and $\gamma$ are hyperparameters.
Here, the term $2\sigma((\beta \lvert \mat{P}_s^{(t+\triangle t)}-\mat{\hat{P}}_s^{(t+\triangle t)}\rvert)^{\gamma})-1)$ serves as the weight for each case (i.e., $s$, $t$, and $\triangle t$ triple), and the weight increases as the prediction error $\lvert \mat{P}_s^{(t+\triangle t)}-\mat{\hat{P}}_s^{(t+\triangle t)}\rvert$ grows, which can be interpreted as difficulty. The hyperparameters $\beta$ and $\gamma$ control the scaling and sensitivity of the weight.
The loss function in Eq.~\eqref{eq:focalloss} is computed and aggregated across all stations and time steps during training for use in the curriculum learning process (Section~\ref{sec:proposed:training:curriculum}).

While the weight in Eq.~\eqref{eq:focalloss} is not directly defined based on 
$PM_{2.5}$ levels, extreme $PM_{2.5}$ values are likely to receive larger weights due to the difficulty of predicting rare cases. Thus, the prediction of such extremes is improved.

\section{Experiments}
\label{sec:experiments}
In this section, we evaluate \method to answer the following questions:
\begin{itemize}[leftmargin=*, itemsep=1pt, topsep=1pt]
    \item \textbf{Q1. Effectiveness of \method (Section \ref{sec:exp:eff}).} 
    How accurate is \method in nowcasting for different lead times and pollution levels?
    \item \textbf{Q2. Ablation Study (Section~\ref{exp_ablation}).} 
    How much does each component of \method contribute to its performance? 
    \item \textbf{Q3. Case study for Extreme Air Pollution (Section \ref{exp_case}).} 
    How accurate is \method in predicting extreme air pollution cases ($>75 \mu g/m^{3}$)?
\end{itemize}

\subsection{Experimental Settings}
\label{sec:exp:setting}
Below, we describe our experimental settings.
All experiments were conducted on a server with 512GB of RAM and eight RTX A6000 GPUs.

\subsubsection{Datasets and splits} 
We use aerosol optical depth (AOD) images around South Korea collected hourly by GEO-KOMPSAT-2A for satellite data.
The size of each AOD image is 900 $\times$ 900, with 2km $\times$ 2km resolution.
The length $T_i$ of the input image sequence (excluding one for the current time step) is 12, spanning 12 hours.
Our target stations $S_T$ are 537 ground-based observation stations in South Korea\footnote{\url{https://www.airkorea.or.kr/web/}} and auxiliary stations $S_{C}$ are 583 stations in China.
We use  $6$ ($=d_t$) air quality measures  collected from the stations: $PM_{2.5}$, $PM_{10}$, $O_3$, $NO_2$, $CO$, and $SO_2$.
The length $T_t$ of input time series data (excluding one for the current time step) is $6$, spanning $6$ hours.
For all experiments, we randomly sample 90$\%$ of the dates from 2021 to 2022 for training and use the rest for validation.
All data from 2023 is used for evaluation. 
All main experiments and ablation studies are conducted with three random seeds. 
We report the mean performance, with standard deviations provided in Appendix~\cite{online}.

\setlength{\tabcolsep}{3.0pt} 
\begin{table*}[!t]
\begin{center}
\begin{adjustbox}{max width=\textwidth}
\begin{minipage}{\textwidth}
\caption{
Ablation study results in terms of average CSI score (Avg. CSI), and RMSE. 
Values are means over three seeds. \\
In each setting, the best and the second-best performances are in \textbf{bold} and \underline{underlined}.
}
\label{tab:ablation}%
\resizebox{\textwidth}{!}{
\begin{tabular}{c|c@{ }c|c@{ }c|c@{ }c|c@{ }c|c@{ }c|c@{ }c|c@{ }c|c@{ }c}
\hline
\toprule
\multirow{2}{*}{\begin{tabular}[c]{@{}c@{}}Lead\\  time\end{tabular}} & \multicolumn{2}{c|}{\textbf{\method}} & 
\multicolumn{2}{c|}{w/o Sat.} & \multicolumn{2}{c|}{w/o Dec.} &
\multicolumn{2}{c|}{w/o LN} & \multicolumn{2}{c|}{w/o Curr.} & \multicolumn{2}{c|}{w/o HP} & \multicolumn{2}{c}{w/o HP+Under} & \multicolumn{2}{c}{w/o HP+Over}\\
& Avg. CSI & RMSE & Avg. CSI & RMSE & Avg. CSI & RMSE & Avg. CSI & RMSE & Avg. CSI & RMSE & Avg. CSI & RMSE & Avg. CSI & RMSE & Avg. CSI & RMSE\\
\midrule
1 hr. & \textbf{0.758} & \textbf{4.008} & \underline{0.757} & \underline{4.014} & 0.750 & 4.106 & 0.752 & 4.063 & 0.747 & 4.167 & 0.746 & 4.133 & 0.705 & 4.635 & 0.713 & 4.487 \\
2 hr. & \textbf{0.688} & \textbf{5.201} & \underline{0.687} & \underline{5.217} & 0.675 & 5.361 & 0.681 & 5.225 & 0.675 & 5.389 & 0.672 & 5.358 & 0.619 & 6.055 & 0.633 & 5.776 \\
3 hr. & \textbf{0.636} & \textbf{6.134} & \underline{0.633} & 6.160 & 0.623 & 6.307 & 0.626 & \underline{6.144} & 0.622 & 6.329 & 0.616 & 6.306 & 0.556 & 7.133 & 0.580 & 6.708 \\
4 hr. & \textbf{0.593} & \underline{6.920} & \underline{0.589} & 6.964 & 0.581 & 7.109 & 0.581 & \textbf{6.918} & 0.578 & 7.137 & 0.571 & 7.087 & 0.512 & 7.993 & 0.539 & 7.457 \\
5 hr. & \textbf{0.556} & \underline{7.613} & \underline{0.551} & 7.673 & 0.542 & 7.841 & 0.544 & \textbf{7.576} & 0.541 & 7.854 & 0.529 & 7.749 & 0.478 & 8.710 & 0.506 & 8.093 \\
6 hr. & \textbf{0.522} & \underline{8.231} & \underline{0.518} & 8.287 & 0.507 & 8.488 & 0.511 & \textbf{8.171} & 0.507 & 8.471 & 0.492 & 8.333 & 0.451 & 9.296 & 0.476 & 8.656 \\
\bottomrule
\hline
\end{tabular}
}
\end{minipage}
\end{adjustbox}
\end{center}
\end{table*}

\subsubsection{Baseline methods}
\label{sec:exp:setting:baseline}
We use eight baseline methods, including multimodal models \cite{ko2022deep,boussif2023improving}, advanced time series forecasting models \cite{6795963,vaswani2017attention,wu2023timesnet,wang2023timemixer}, and specialized air quality forecasting models \cite{liang2023airformer,teng202372}, categorized as follows:
\begin{itemize}[leftmargin=*, itemsep=1pt, topsep=1pt]
    \item For baseline methods that use both ground-based observations and satellite images, we adapt (a) ASOC+ \cite{ko2022deep}, the state-of-the-art precipitation nowcasting method, for $PM_{2.5}$ prediction. Specifically, we replace radar images with AOD images and modify the output from precipitation class probabilities to absolute $PM_{2.5}$ values. We also use (b) CrossViViT-MS, which is an adapted version of CrossViViT \cite{boussif2023improving} for multi-station forecasting.
    \item For baseline methods using only ground-based observations, we use (c) a vanilla LSTM model with an encoder-decoder structure \cite{6795963}, and (d) a vanilla Transformer model~\cite{vaswani2017attention}.
    In addition, we use two state-of-the-art time series forecasting methods: (e) TimesNet \cite{wu2023timesnet}, and (f) TimeMixer~\cite{wang2023timemixer}.
    \item Lastly, we use (g) AirFormer \cite{liang2023airformer} and (h) GNN-LSTM \cite{teng202372}, which are state-of-the-art $PM_{2.5}$ forecasting models based on transformers and graph neural networks, respectively.
\end{itemize}
For ASOC+, TimesNet, TimeMixer, and AirFormer, we use open-source implementations. 
We equip ASOC+ with DeepRaNE \cite{ko2022effective} as in \cite{ko2022deep}.
For these baselines, we use the sequence of ground-based observations on air quality with positional encoding on location and time for prediction as described in \ref{sec:proposed:encoder}. CrossViViT-MS and GNN-LSTM were implemented under our station-wise multivariate forecasting setting across multiple monitoring stations.
{Detailed experimental settings and hyperparameters} are provided in Appendix~\cite{online}.

\subsubsection{Evaluation metrics}
For evaluation, we use both regression metrics and classification metrics for each lead time.
As regression metrics, we use root mean square error (RMSE) and mean absolute error (MAE).
For classification metrics, according to \cite{ho2023pm2}, we divide $PM_{2.5}$ values $P$ (in $\mu g/m^{3}$) into 4 classes:
(1) \textit{Severity 1} for $P \leq 15$, (2) \textit{Severity 2} for $15 < P \leq 35$, (3) \textit{Severity 3} for $35 < P \leq 75$, and (4) \textit{Severity 4} for $75 < P$.
The $PM_{2.5}$ values observed from stations in Korea are imbalanced across classes, with the following distribution: Severity 1 (53.5\%), Severity 2 (36.5\%), Severity 3 (9.1\%), and Severity 4 (0.9\%).
Based on these classes, we define three cumulative classes, which are each (a) \textit{Severity 2 or worse} ($P > 15$), (b) \textit{Severity 3 or worse} ($P > 35$), and (c) \textit{Severity 4} ($P > 75$), to evaluate severe air pollution detection, which is the main purpose of air pollution nowcasting.
For classification metrics, we used the critical success index (CSI) and F1 score for evaluation. 
Definitions of the evaluation metrics are provided in Appendix~\cite{online}.
\begin{figure}[!t]
    \vspace{-2mm}
    \centering
    \includegraphics[width=0.45\textwidth]{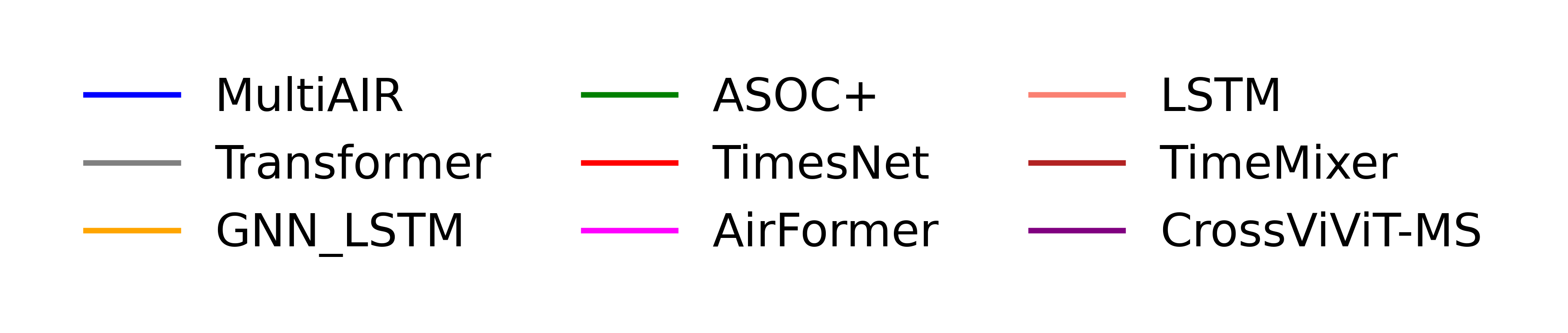} \\
    \vspace{-4mm}
    \captionsetup[subfloat]{justification=centering}
    \subfloat[CSI score for \\ \textit{Severity 2 or worse}\label{fig:class2_csi}]{
        \includegraphics[width=0.15\textwidth]{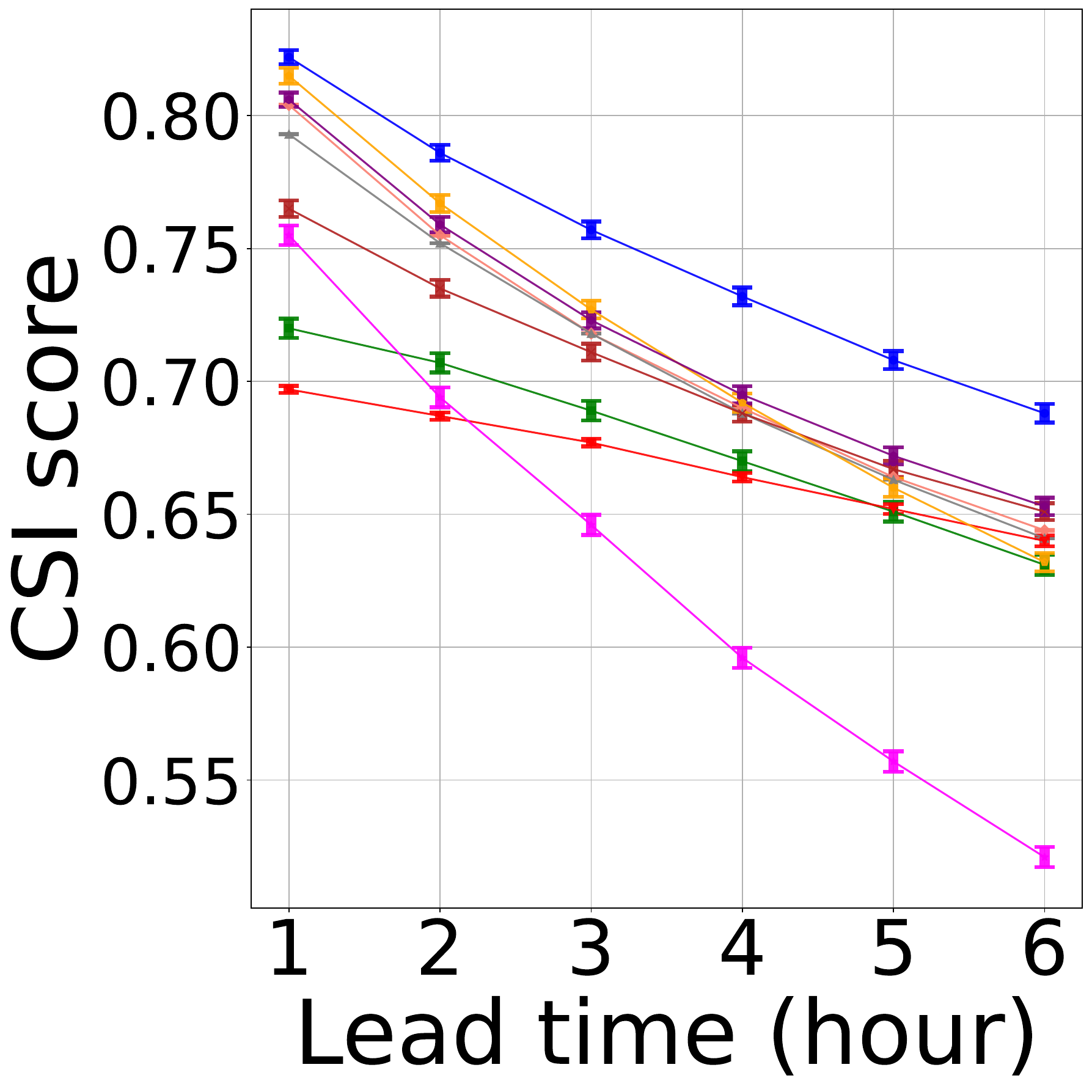}
    }
    \subfloat[CSI score for \\ \textit{Severity 3 or worse}\label{fig:class3_csi}]{
        \includegraphics[width=0.15\textwidth]{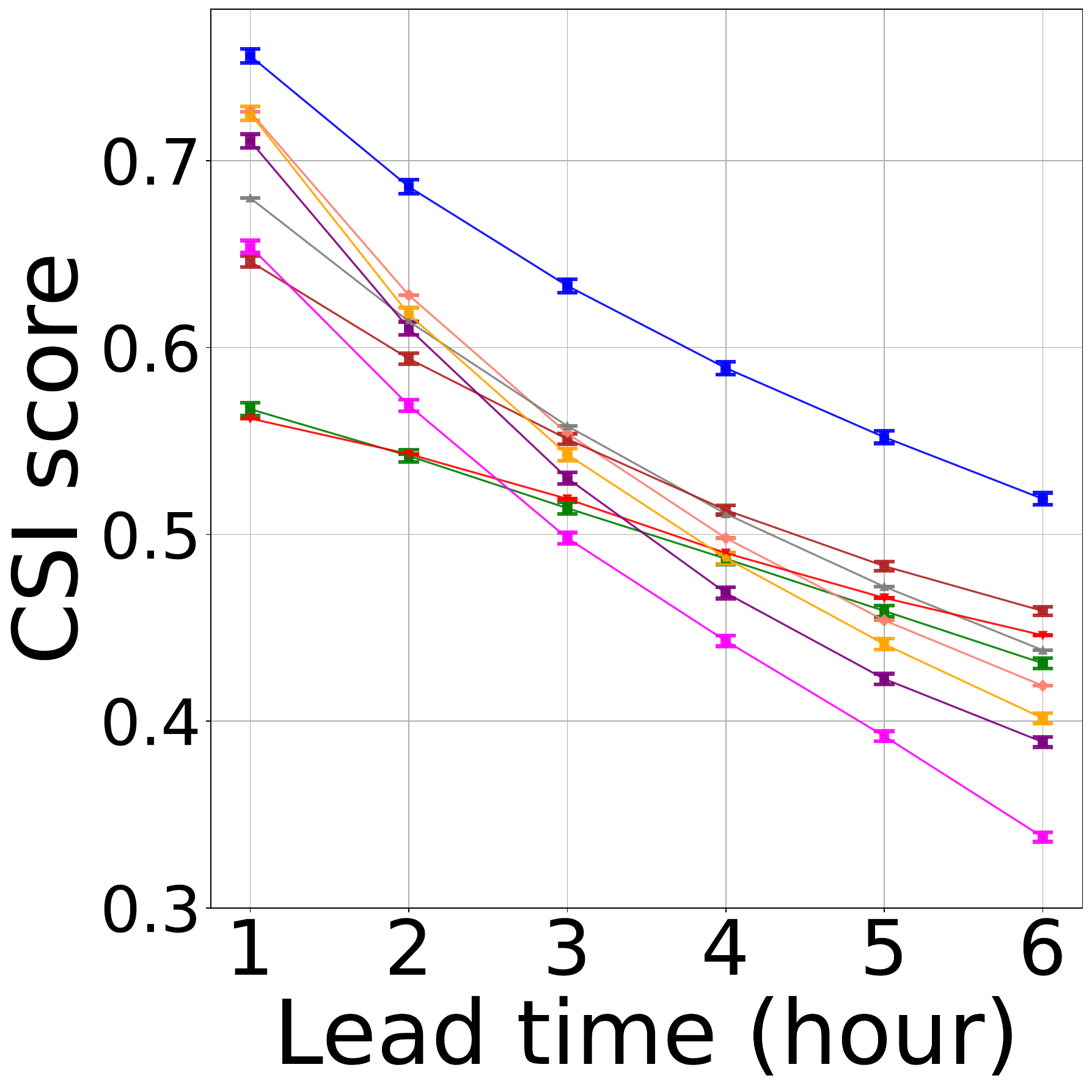}
    }
    \subfloat[CSI score for \\ \textit{Severity 4}\label{fig:class4_csi}]{
        \includegraphics[width=0.15\textwidth]{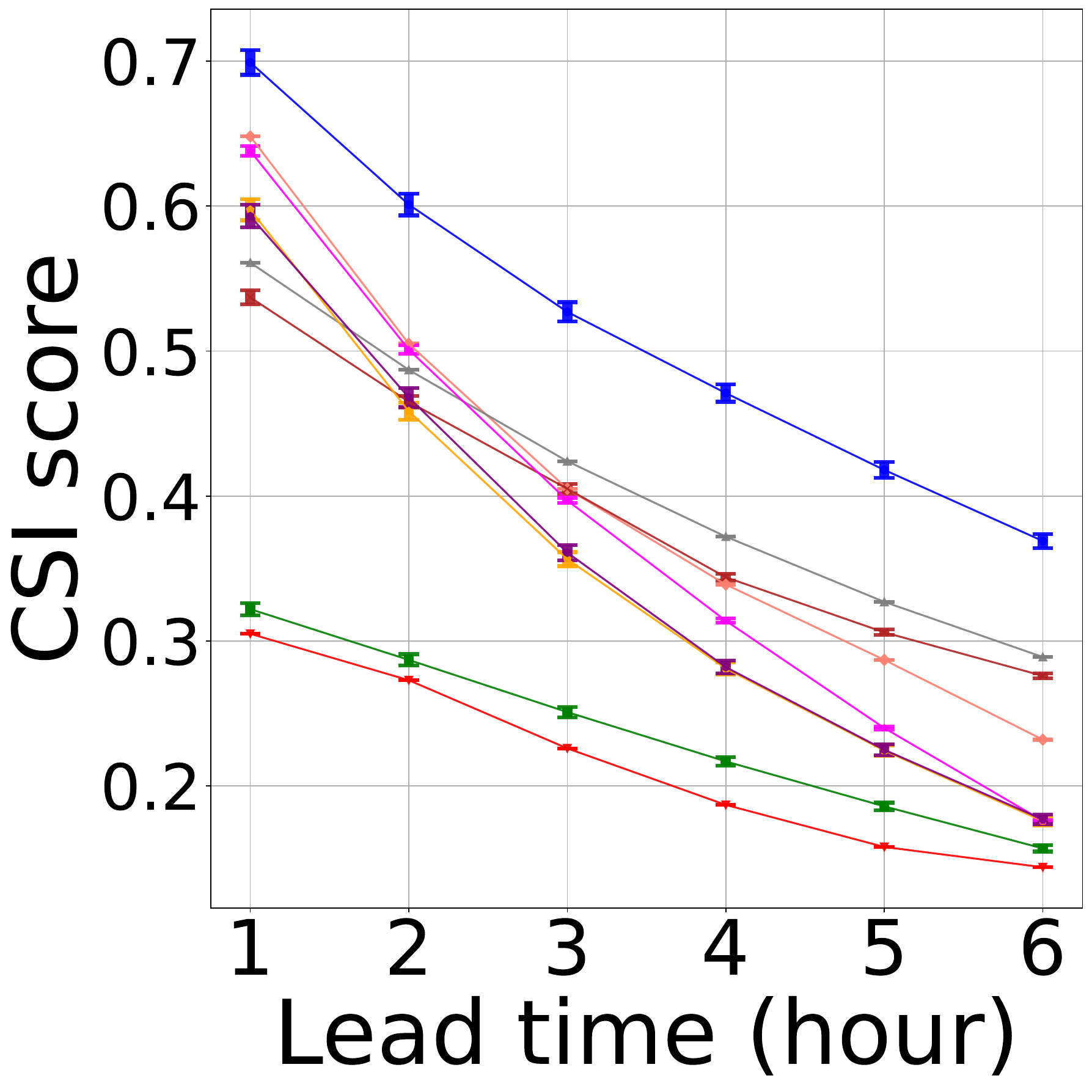}
    } \\
    \vspace{-2mm}
    \subfloat[F1 score for \\ \textit{Severity 2 or worse}\label{fig:class2_f1}]{
        \includegraphics[width=0.15\textwidth]{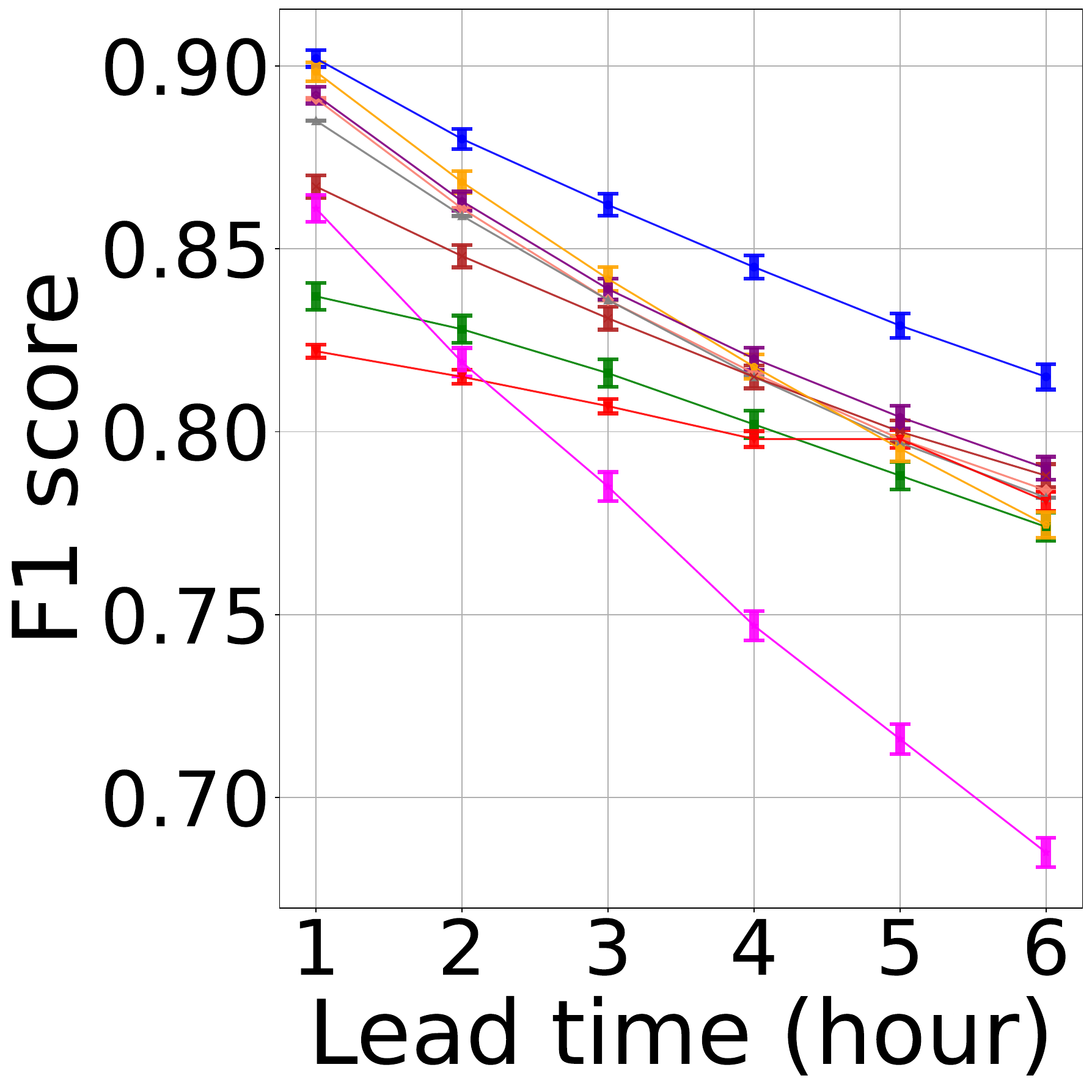}
    } 
    \subfloat[F1 score for \\ \textit{Severity 3 or worse}\label{fig:class3_f1}]{
        \includegraphics[width=0.15\textwidth]{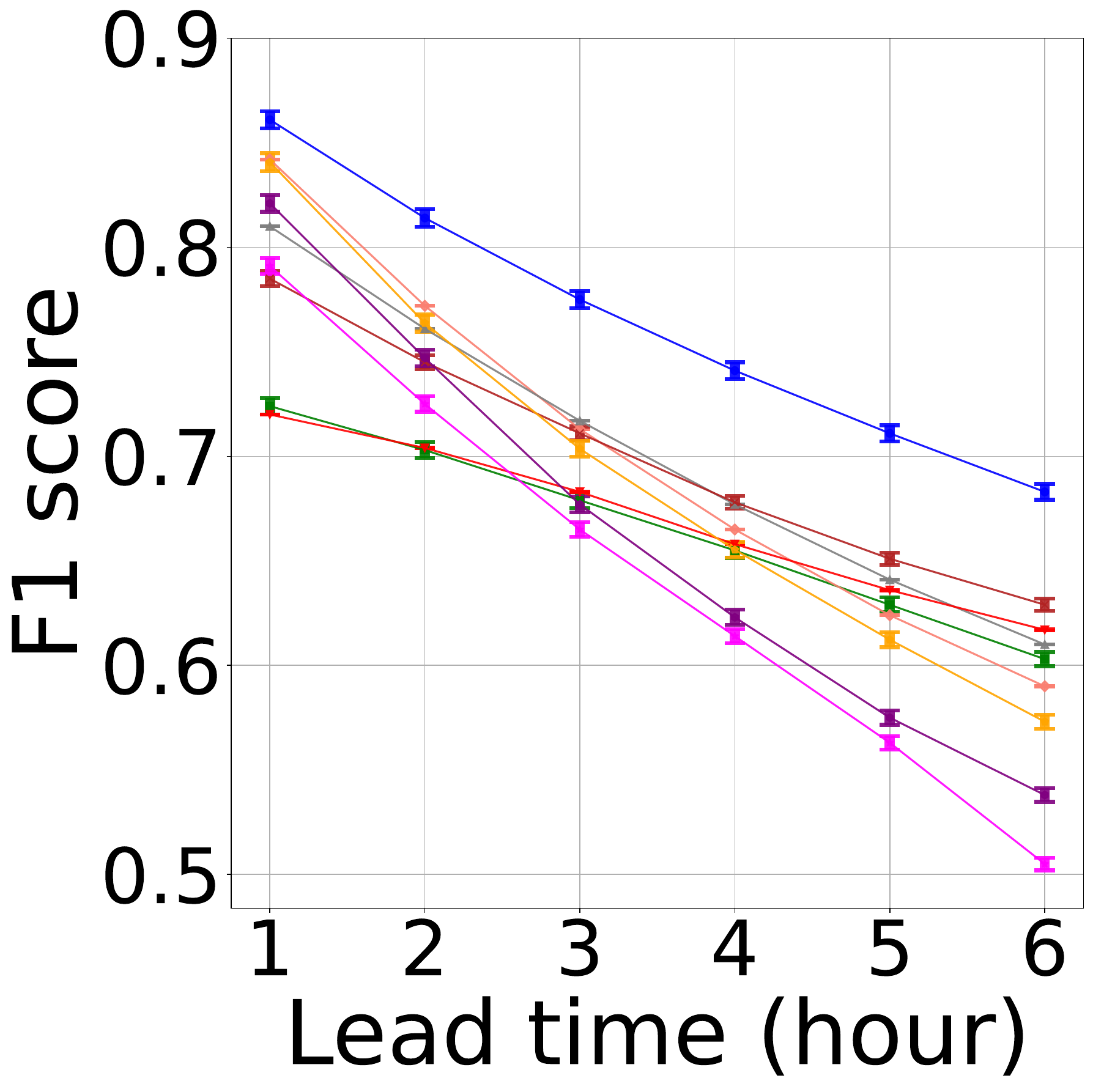}
    }
    \subfloat[F1 score for \\ \textit{Severity 4}\label{fig:class4_f1}]{
        \includegraphics[width=0.15\textwidth]{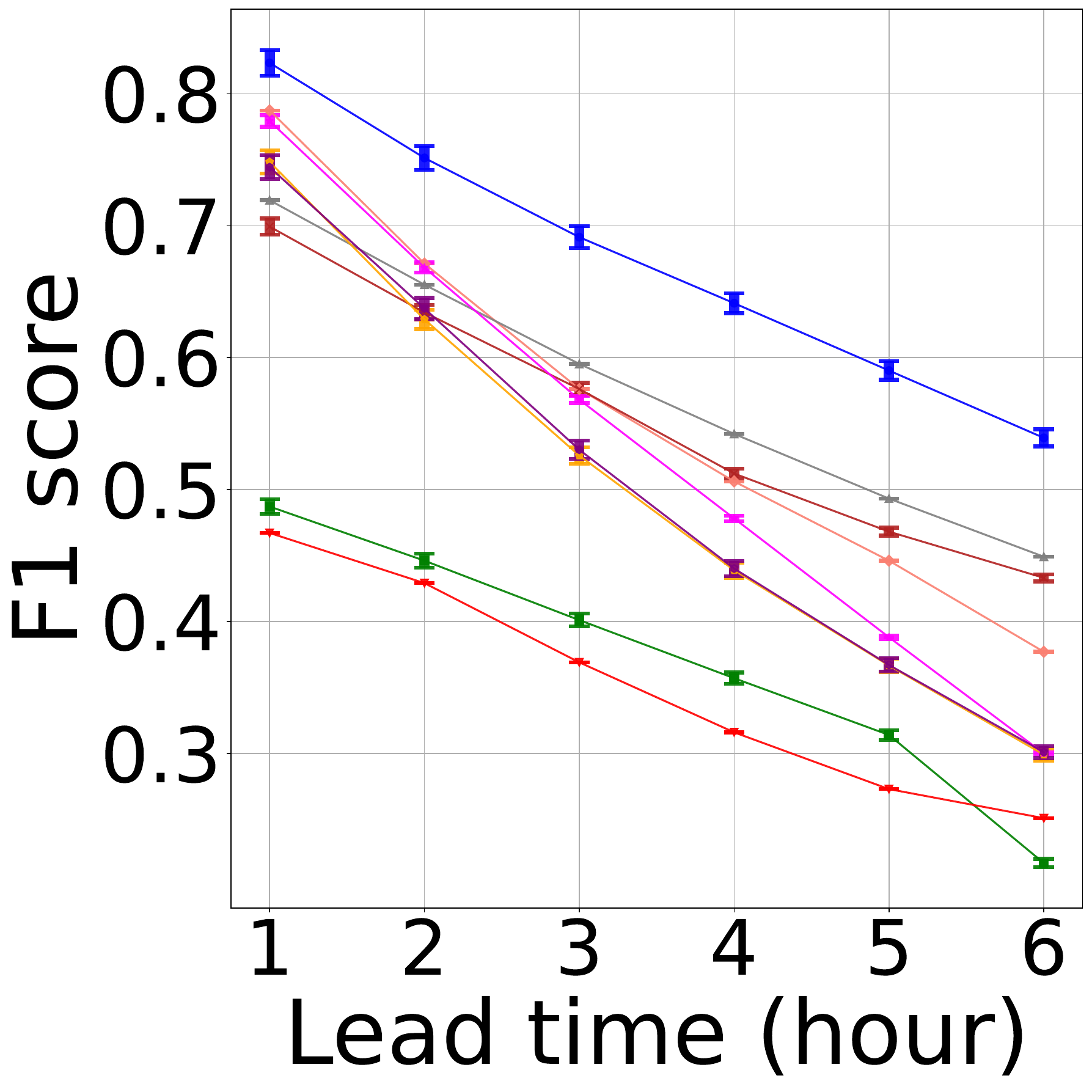}
    }
    \caption{Predictive performances on the test set evaluated using classification metrics (CSI and F1 scores, where higher values indicate better performance). 
\method performs best across all pollution levels and lead times. Error bars indicate the standard error of the mean across test samples.}
    \label{fig:classification}
\end{figure}


\begin{figure}[t]
    \centering
    \vspace{-2mm}
    \includegraphics[width=0.43\textwidth]{legend2.png} \\
    \vspace{-4mm}
    \captionsetup[subfloat]{justification=centering}
    \subfloat[RMSE\label{fig:rmse}]{
        \includegraphics[width=0.2\textwidth]{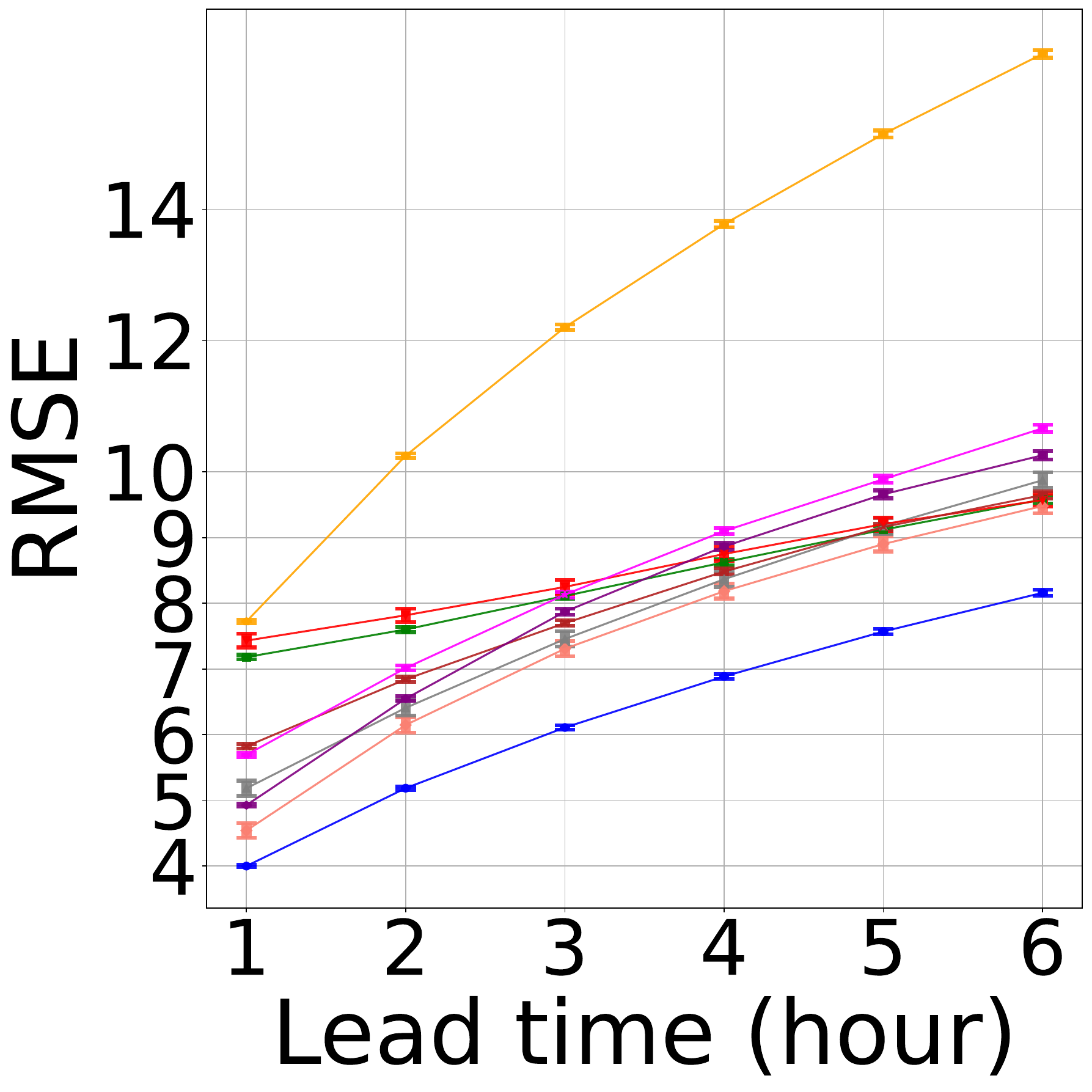}
    }
    \hspace{5mm}
    \subfloat[MAE\label{fig:mae}]{
        \includegraphics[width=0.2\textwidth]{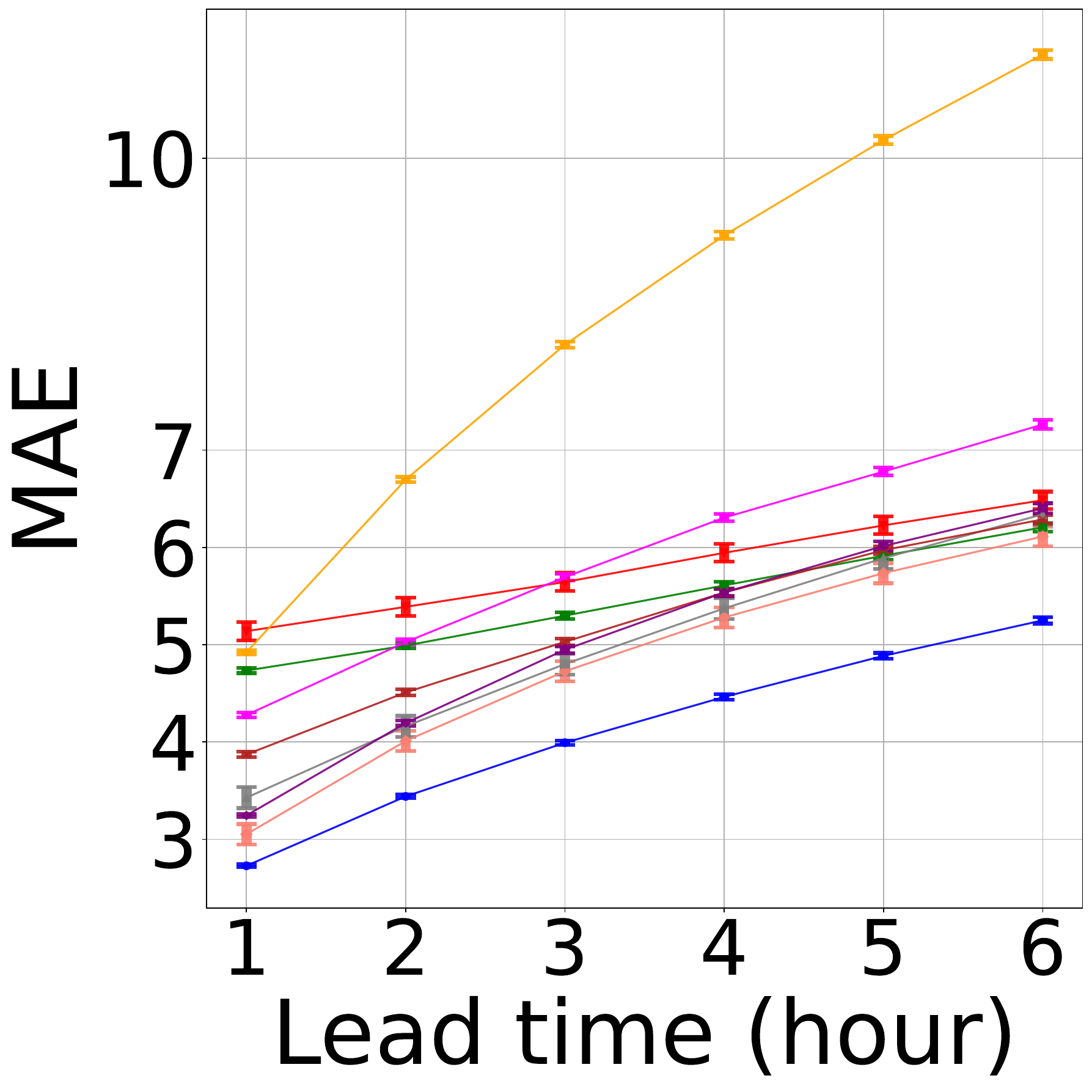}
    }
    \caption{Predictive performances on the test set evaluated using regression metrics (RMSE and MAE, where lower values indicate better performance). \method performs best across all lead times. Error bars indicate the standard error of the mean across test samples.} 
    \label{fig:regression}
\end{figure}

\subsection{Effectiveness of \method}\label{sec:exp:eff}
We demonstrate the effectiveness of \method by comparing its performance against the baseline methods described in Section \ref{sec:exp:setting:baseline}.
As shown in Figure~\ref{fig:classification}, where classification metrics are used,
\method outperforms all baseline methods across all pollution levels and lead times, achieving an average CSI score that is 29.7\% higher than the strongest baseline.
Notably, 
for \textit{Severity 4}, \method achieves, on average, 66.5\% higher CSI and 46.2\% higher F1 score, demonstrating its strong effectiveness in predicting high pollution levels.
Also, as shown in Figure~\ref{fig:regression}, \method outperforms all baseline methods across all lead times in terms of regression metrics.
Specifically, it achieves an average RMSE reduction of 19.9\% compared to the strongest baseline.
In Appendix~\cite{online}, we provide the detailed numerical values for the figures, and we show that {\method achieves the best performance across all additional metrics, including ACC, POD, and NME, while achieving the second-best performance in FAR.}

In addition, we evaluate inference time on the test set. As shown in Table \ref{tab:inference_time}, \method takes longer than the baselines due to its image encoding process, but the per-sample inference time remains in the millisecond range. In practical nowcasting scenarios, such latency is negligible compared to the forecast horizon, which typically spans 1–6 hours.

\subsection{Ablation Study}
\label{exp_ablation}
\label{sec:exp:ablation}

We conduct an ablation study to evaluate the contribution of each component of \method.
To this end, we consider \textbf{w/o Sat.}, which excludes satellite images; \textbf{w/o Dec.}, which replaces the proposed decoder with MLP-based satellite-image fusion; \textbf{w/o LN}, which removes learnable normalization and denormalization; and \textbf{w/o Curr.}, which removes curriculum learning.
We also evaluate high-pollution handling variants: \textbf{w/o HP}, \textbf{w/o HP+Under}, and \textbf{w/o HP+Over}, which remove both focal-R loss and learnable normalization and use no sampling, undersampling, and oversampling, respectively.
We follow the evaluation protocol in Section~\ref{sec:exp:eff}, and provide full results with additional metrics in Appendix~\cite{online}.

Table~\ref{tab:ablation} reports the results in terms of Avg. CSI over the three cumulative pollution classes and RMSE.
\method achieves the best Avg. CSI and the lowest RMSE for lead times of 1--3 hours.
Although \textbf{w/o LN} achieves slightly lower RMSE at longer lead times, \method consistently achieves higher Avg. CSI, highlighting the benefit of learnable normalization.
The degradation of \textbf{w/o Sat.} and \textbf{w/o Dec.} confirms the benefit of satellite imagery and the proposed multimodal decoder, while the lower performance of \textbf{w/o Curr.} supports the role of curriculum learning for multi-step nowcasting.
Moreover, \textbf{w/o HP}, \textbf{w/o HP+Under}, and \textbf{w/o HP+Over} all underperform \method, indicating that conventional sampling strategies are less effective than the proposed combination of focal-R loss and learnable normalization for high-PM$_{2.5}$ prediction.

In addition, we evaluate the sensitivity of \method to key hyperparameters; refer to Appendix~\cite{online} for the results.

\begin{table}[!t]
\centering
\caption{Average inference time (ms) per sample on the test set. Although \method incurs additional cost due to image encoding, such latency is negligible in practical nowcasting scenarios forecasting 1–6 hours ahead.}
\label{tab:inference_time}
\scriptsize
\begin{tabular}{lcccc}
\toprule
\textbf{Model}
& \method
& ASOC+
& CrossViViT-MS
& LSTM \\

\midrule
Inference time (ms)
& 32.82
& 28.70
& 28.69
& 3.08\\
\bottomrule
\end{tabular}

\vspace{1mm}

\begin{tabular}{lccccc}
\toprule
& Transformer
& TimesNet
& TimeMixer
& GNN-LSTM
& Airformer \\
\midrule
& 4.94 
& 17.80
& 5.83
& 24.77
& 7.73 \\
\bottomrule
\end{tabular}
\end{table}

\begin{figure}[!t]
    \vspace{-3.5mm}
    \includegraphics[width=\columnwidth]{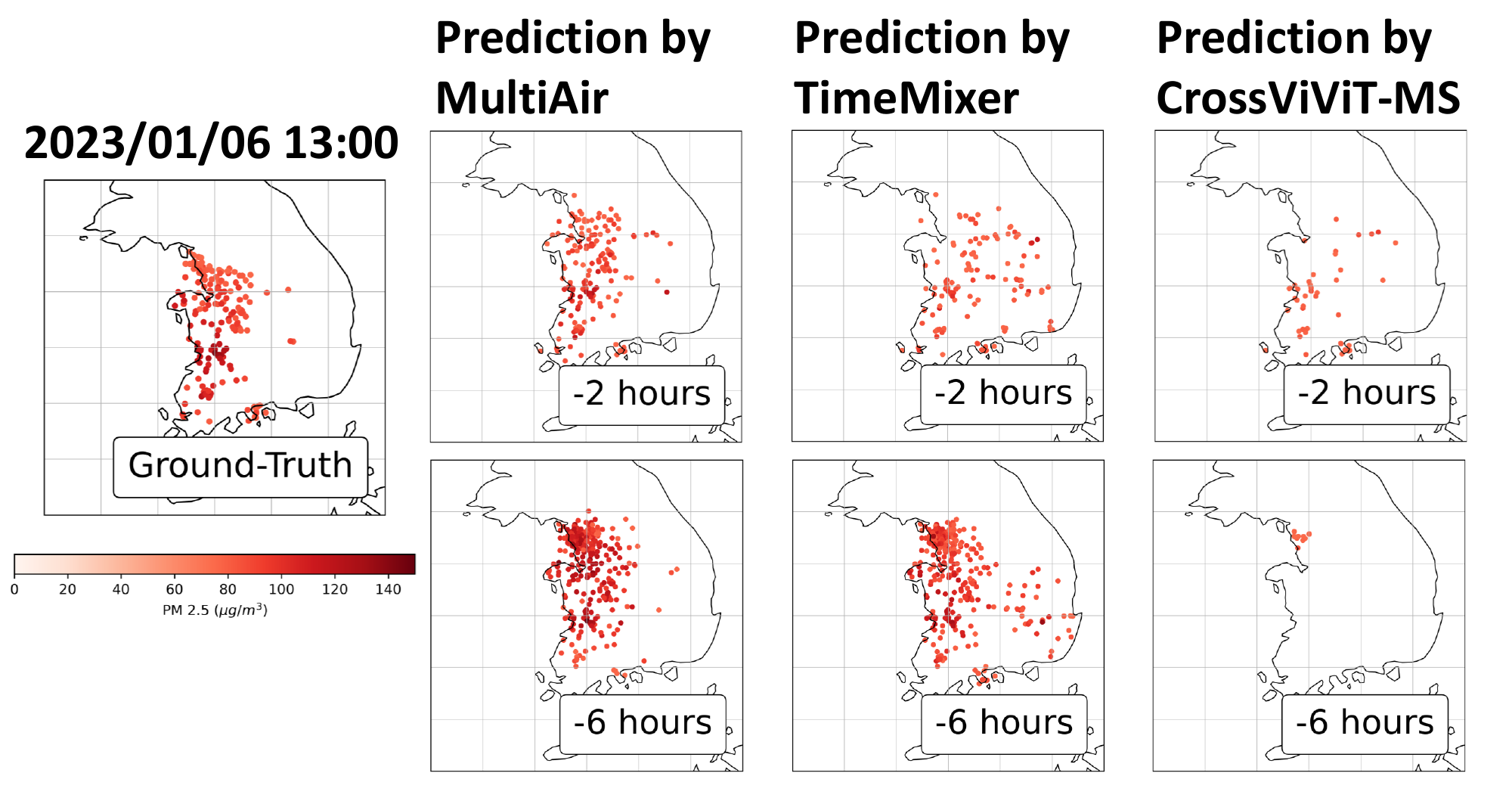}
    \caption{Prediction results by \method, TimeMixer, and CrossViViT-MS for extreme air pollution case (January 6, 2023 at 1 pm). 
    For visibility, we only display observations and predictions of \textit{Severity 4} ($> 75\mu g/m^{3}$).
    The figure on the left shows the ground-truth $PM_{2.5}$ values, and the other images show the predicted $PM_{2.5}$ values at different lead times. 
    }
    \label{fig:exp_case}
\end{figure}

\subsection{Case Study for Extreme Air Pollution}
\label{exp_case}
Figure \ref{fig:exp_case} presents a case study of extreme air pollution events for \textit{Severity 4}, visualizing predictions across lead times. \method shows high prediction accuracy at a short lead time (2 hours) and, notably, continues to outperform competing models even at a longer lead time of 6 hours, accurately capturing extreme air pollution events. 

\section{Conclusions}
\label{sec:conclusion}
In this paper, we introduced \method, a novel multimodal learning approach for $PM_{2.5}$ nowcasting.
First, to address the challenge posed by the irregular spatial distribution of ground-based observations, \method integrates satellite images as an external information source for data fusion.
Second, to enhance effectiveness in extreme pollution cases, which are challenging to predict due to their rarity, \method employs learnable normalization and a specialized loss function.
Lastly, to alleviate the difficulty of predicting for a longer lead time, \method combines curriculum learning with an auto-regressive decoder structure.

Extensive experiments on three years of real-world data show that \method consistently outperforms state-of-the-art methods across all lead times (up to 6 hours), achieving 29.7\% higher CSI and 19.9\% lower RMSE than the strongest baseline. Ablation and case studies further validate its design and effectiveness in predicting extreme pollution events.
For reproducibility, our source code and datasets are available at \url{https://github.com/jaewan01/MultiAir}.


{\small \myparagraph{\textbf{Acknowledgements.}}
This study was supported by a grant from the National Institute of Environmental Research (NIER), funded by the Ministry of Climate, Energy and Environment (MCEE) of the Republic of Korea (NIER-2025-01-01-017, NIER-2025-04-02-032). This work was partly supported by Institute of Information \& Communications Technology Planning \& Evaluation (IITP) grant funded by the Korea government (MSIT) (RS-2025-02653113, High-Performance Research AI Computing Infrastructure Support at the 2 PFLOPS Scale). This research was partly supported by the ``Advanced GPU Utilization Support Program'' funded by the Government of the Republic of Korea (Ministry of Science and ICT) (05-26-04-0100).}

\bibliographystyle{IEEEtran}
\bibliography{ref}


\appendices

\section{Detailed Numerical Results of Nowcasting Effectiveness}
\label{appendix:table}

Tables~\ref{tab:res_class_copy} and~\ref{tab:res_reg} report the detailed numerical values used for Figures~2 and 3 in the main paper, respectively. We report the mean and standard deviation over three runs with different random seeds.
As mentioned in Section~V-B, \method outperforms all baseline methods across all lead times, in terms of both classification and regression metrics. 

\begin{table*}[t]
\centering
\captionsetup{font=small}
\begin{center}
\begin{minipage}{\textwidth}
\caption{
Performance on the test set evaluated using classification metrics (CSI and F1 scores, where higher values indicate better performance). 
Results are reported as mean $\pm$ standard deviation over three random seeds.
\method performs best across all pollution levels and lead times.
In each setting, the best and the second-best performances are in \textbf{bold} and \underline{underlined}.}
\label{tab:res_class_copy}%
\setlength{\tabcolsep}{2pt}
\setlength{\aboverulesep}{0.5ex}   
\setlength{\belowrulesep}{0.5ex}   
\resizebox{\textwidth}{!}{
\begin{tabular}{c|c|cccccccc|c}
\toprule
Metric
& Lead time
& ASOC+
& CrossViViT-MS
& LSTM
& Transformer 
& TimesNet
& TimeMixer
& AirFormer 
& GNN-LSTM
& \textbf{\method}\\
\midrule
\multirow{7}{*}{
\begin{tabular}{c}
CSI score \\
Sev. 2 or worse \\
($> 15 \mu g / m^{3}$)
\end{tabular}
}
& 1 & 0.721 $\pm$ 0.003 & 0.795 $\pm$ 0.014 & 0.797 $\pm$ 0.006 & 0.743 $\pm$ 0.043 & 0.685 $\pm$ 0.011 & 0.787 $\pm$ 0.003 & 0.755 $\pm$ 0.011 & \underline{0.805} $\pm$ 0.003 & \textbf{0.822} $\pm$ 0.000\\
& 2 & 0.705 $\pm$ 0.004 & 0.752 $\pm$ 0.008 & 0.711 $\pm$ 0.035 & 0.675 $\pm$ 0.011 & 0.742 $\pm$ 0.005 & 0.749 $\pm$ 0.005 & 0.704 $\pm$ 0.015 & \underline{0.758} $\pm$ 0.005 & \textbf{0.786} $\pm$ 0.000\\
& 3 & 0.687 $\pm$ 0.004 & 0.719 $\pm$ 0.005 & 0.711 $\pm$ 0.003 & 0.683 $\pm$ 0.028 & 0.665 $\pm$ 0.012 & 0.697 $\pm$ 0.012 & 0.666 $\pm$ 0.024 & \underline{0.720} $\pm$ 0.006 & \textbf{0.757} $\pm$ 0.000\\
& 4 & 0.667 $\pm$ 0.004 & \underline{0.693} $\pm$ 0.002 & 0.681 $\pm$ 0.003 & 0.660 $\pm$ 0.023 & 0.652 $\pm$ 0.012 & 0.678 $\pm$ 0.006 & 0.631 $\pm$ 0.032 & 0.688 $\pm$ 0.007 & \textbf{0.732} $\pm$ 0.001\\
& 5 & 0.647 $\pm$ 0.004 & \underline{0.671} $\pm$ 0.001 & 0.655 $\pm$ 0.002 & 0.641 $\pm$ 0.017 & 0.641 $\pm$ 0.012 & 0.645 $\pm$ 0.014 & 0.601 $\pm$ 0.038 & 0.660 $\pm$ 0.008 & \textbf{0.709} $\pm$ 0.001\\
& 6 & 0.628 $\pm$ 0.004 & \underline{0.653} $\pm$ 0.001 & 0.632 $\pm$ 0.002 & 0.623 $\pm$ 0.013 & 0.630 $\pm$ 0.011 & 0.637 $\pm$ 0.008 & 0.576 $\pm$ 0.047 & 0.635 $\pm$ 0.010 & \textbf{0.689} $\pm$ 0.001\\
\cmidrule(lr){2-11}
 & Avg. & 0.676 $\pm$ 0.004 & \underline{0.714} $\pm$ 0.005 & 0.704 $\pm$ 0.004 & 0.677 $\pm$ 0.027 & 0.658 $\pm$ 0.011 & 0.698 $\pm$ 0.008 & 0.656 $\pm$ 0.028 & 0.711 $\pm$ 0.006 & \textbf{0.749} $\pm$ 0.000\\

\midrule
\multirow{7}{*}{
\begin{tabular}{c}
F1 score \\
Sev. 2 or worse \\
($> 15 \mu g / m^{3}$)
\end{tabular}
}
& 1 & 0.838 $\pm$ 0.002 & 0.886 $\pm$ 0.009 & 0.887 $\pm$ 0.004 & 0.852 $\pm$ 0.028 & 0.813 $\pm$ 0.008 & 0.881 $\pm$ 0.002 & 0.861 $\pm$ 0.007 & \underline{0.892} $\pm$ 0.002 & \textbf{0.902} $\pm$ 0.000\\
& 2 & 0.827 $\pm$ 0.003 & 0.859 $\pm$ 0.005 & 0.857 $\pm$ 0.003 & 0.831 $\pm$ 0.024 & 0.806 $\pm$ 0.008 & 0.852 $\pm$ 0.003 & 0.826 $\pm$ 0.010 & \underline{0.862} $\pm$ 0.003 & \textbf{0.880} $\pm$ 0.000\\
& 3 & 0.814 $\pm$ 0.003 & \underline{0.837} $\pm$ 0.003 & 0.831 $\pm$ 0.002 & 0.812 $\pm$ 0.020 & 0.799 $\pm$ 0.008 & 0.821 $\pm$ 0.008 & 0.799 $\pm$ 0.017 & \underline{0.837} $\pm$ 0.004 & \textbf{0.862} $\pm$ 0.000\\
& 4 & 0.800 $\pm$ 0.003 & \underline{0.819} $\pm$ 0.001 & 0.810 $\pm$ 0.002 & 0.795 $\pm$ 0.016 & 0.789 $\pm$ 0.009 & 0.808 $\pm$ 0.004 & 0.774 $\pm$ 0.025 & 0.815 $\pm$ 0.005 & \textbf{0.845} $\pm$ 0.000\\
& 5 & 0.786 $\pm$ 0.003 & \underline{0.803} $\pm$ 0.000 & 0.791 $\pm$ 0.001 & 0.781 $\pm$ 0.013 & 0.781 $\pm$ 0.009 & 0.784 $\pm$ 0.010 & 0.751 $\pm$ 0.030 & 0.795 $\pm$ 0.006 & \textbf{0.830} $\pm$ 0.001\\
& 6 & 0.771 $\pm$ 0.003 & \underline{0.790} $\pm$ 0.001 & 0.775 $\pm$ 0.002 & 0.768 $\pm$ 0.010 & 0.773 $\pm$ 0.008 & 0.778 $\pm$ 0.006 & 0.730 $\pm$ 0.038 & 0.777 $\pm$ 0.007 & \textbf{0.816} $\pm$ 0.001\\
\cmidrule(lr){2-11}
 & Avg. & 0.806 $\pm$ 0.003 & \underline{0.832} $\pm$ 0.003 & 0.825 $\pm$ 0.002 & 0.806 $\pm$ 0.018 & 0.793 $\pm$ 0.008 & 0.821 $\pm$ 0.006 & 0.790 $\pm$ 0.021 & 0.830 $\pm$ 0.004 & \textbf{0.856} $\pm$ 0.000\\

\midrule

\multirow{7}{*}{
\begin{tabular}{c}
CSI score \\
Sev. 3 or worse \\
($> 35 \mu g / m^{3}$)
\end{tabular}
}
& 1 & 0.568 $\pm$ 0.011 & 0.701 $\pm$ 0.014 & \underline{0.710} $\pm$ 0.013 & 0.562 $\pm$ 0.093 & 0.550 $\pm$ 0.004 & 0.695 $\pm$ 0.005 & 0.694 $\pm$ 0.031 & 0.709 $\pm$ 0.004 & \textbf{0.755} $\pm$ 0.001\\
& 2 & 0.542 $\pm$ 0.012 & 0.603 $\pm$ 0.010 & 0.601 $\pm$ 0.020 & 0.514 $\pm$ 0.080 & 0.530 $\pm$ 0.003 & 0.599 $\pm$ 0.013 & 0.606 $\pm$ 0.028 & \underline{0.609} $\pm$ 0.001 & \textbf{0.684} $\pm$ 0.002\\
& 3 & 0.514 $\pm$ 0.011 & 0.523 $\pm$ 0.011 & 0.512 $\pm$ 0.032 & 0.474 $\pm$ 0.068 & 0.505 $\pm$ 0.009 & 0.511 $\pm$ 0.021 & \underline{0.542} $\pm$ 0.028 & 0.541 $\pm$ 0.003 & \textbf{0.631} $\pm$ 0.002\\
& 4 & 0.486 $\pm$ 0.011 & 0.463 $\pm$ 0.009 & 0.441 $\pm$ 0.044 & 0.440 $\pm$ 0.057 & 0.475 $\pm$ 0.014 & 0.470 $\pm$ 0.015 & 0.484 $\pm$ 0.028 & \underline{0.492} $\pm$ 0.004 & \textbf{0.588} $\pm$ 0.002\\
& 5 & \underline{0.458} $\pm$ 0.011 & 0.414 $\pm$ 0.010 & 0.375 $\pm$ 0.062 & 0.411 $\pm$ 0.048 & 0.450 $\pm$ 0.016 & 0.414 $\pm$ 0.025 & 0.432 $\pm$ 0.031 & 0.451 $\pm$ 0.006 & \textbf{0.551} $\pm$ 0.002\\
& 6 & \underline{0.433} $\pm$ 0.011 & 0.377 $\pm$ 0.009 & 0.324 $\pm$ 0.078 & 0.387 $\pm$ 0.041 & 0.429 $\pm$ 0.014 & 0.381 $\pm$ 0.017 & 0.386 $\pm$ 0.038 & 0.416 $\pm$ 0.007 & \textbf{0.519} $\pm$ 0.001\\
\cmidrule(lr){2-11}
 & Avg. & 0.500 $\pm$ 0.011 & 0.513 $\pm$ 0.010 & 0.494 $\pm$ 0.0415 & 0.465 $\pm$ 0.065 & 0.490 $\pm$ 0.010 & 0.512 $\pm$ 0.016 & 0.524 $\pm$ 0.031 & \underline{0.536} $\pm$ 0.004 & \textbf{0.621} $\pm$ 0.001\\

\midrule
\multirow{7}{*}{
\begin{tabular}{c}
F1 score \\
Sev. 3 or worse \\
($> 35 \mu g / m^{3}$)
\end{tabular}
}
& 1 & 0.725 $\pm$ 0.009 & 0.824 $\pm$ 0.009 & \underline{0.831} $\pm$ 0.009 & 0.717 $\pm$ 0.074 & 0.710 $\pm$ 0.003 & 0.820 $\pm$ 0.003 & 0.819 $\pm$ 0.022 & 0.830 $\pm$ 0.003 & \textbf{0.861} $\pm$ 0.001\\
& 2 & 0.703 $\pm$ 0.010 & 0.752 $\pm$ 0.008 & 0.751 $\pm$ 0.016 & 0.677 $\pm$ 0.068 & 0.693 $\pm$ 0.003 & 0.749 $\pm$ 0.010 & 0.755 $\pm$ 0.021 & \underline{0.757} $\pm$ 0.001 & \textbf{0.812} $\pm$ 0.001\\
& 3 & 0.679 $\pm$ 0.010 & 0.687 $\pm$ 0.009 & 0.677 $\pm$ 0.027 & 0.641 $\pm$ 0.061 & 0.671 $\pm$ 0.008 & 0.676 $\pm$ 0.018 & \underline{0.703} $\pm$ 0.024 & 0.702 $\pm$ 0.002 & \textbf{0.774} $\pm$ 0.001\\
& 4 & 0.654 $\pm$ 0.010 & 0.632 $\pm$ 0.009 & 0.611 $\pm$ 0.042 & 0.610 $\pm$ 0.054 & 0.644 $\pm$ 0.013 & 0.639 $\pm$ 0.014 & 0.652 $\pm$ 0.026 & \underline{0.659} $\pm$ 0.004 & \textbf{0.741} $\pm$ 0.001\\
& 5 & \underline{0.628} $\pm$ 0.010 & 0.585 $\pm$ 0.010 & 0.544 $\pm$ 0.065 & 0.582 $\pm$ 0.048 & 0.620 $\pm$ 0.015 & 0.585 $\pm$ 0.025 & 0.603 $\pm$ 0.030 & 0.622 $\pm$ 0.006 & \textbf{0.711} $\pm$ 0.001\\
& 6 & \underline{}0.604 $\pm$ 0.011 & 0.548 $\pm$ 0.010 & 0.486 $\pm$ 0.087 & 0.527 $\pm$ 0.042 & 0.601 $\pm$ 0.013 & 0.551 $\pm$ 0.017 & 0.556 $\pm$ 0.040 & 0.587 $\pm$ 0.007 & \textbf{0.683} $\pm$ 0.001\\
\cmidrule(lr){2-11}
 & Avg. & 0.666 $\pm$ 0.010 & 0.671 $\pm$ 0.009 & 0.650 $\pm$ 0.041 & 0.631 $\pm$ 0.058 & 0.656 $\pm$ 0.009 & 0.670 $\pm$ 0.015 & 0.681 $\pm$ 0.027 & \underline{0.693} $\pm$ 0.004 & \textbf{0.764} $\pm$ 0.001\\

\midrule

\multirow{7}{*}{
\begin{tabular}{c}
CSI score \\
Sev. 4 \\
($> 75 \mu g / m^{3}$)
\end{tabular}
}
& 1 & 0.361 $\pm$ 0.036 & 0.459 $\pm$ 0.205 & 0.561 $\pm$ 0.071 & 0.324 $\pm$ 0.190 & 0.308 $\pm$ 0.106 & \underline{0.590} $\pm$ 0.009 & 0.489 $\pm$ 0.159 & 0.558 $\pm$ 0.011 & \textbf{0.696} $\pm$ 0.005\\
& 2 & 0.322 $\pm$ 0.031 & 0.337 $\pm$ 0.167 & 0.382 $\pm$ 0.094 & 0.279 $\pm$ 0.166 & 0.273 $\pm$ 0.105 & \underline{0.429} $\pm$ 0.012 & 0.389 $\pm$ 0.125 & 0.426 $\pm$ 0.014 & \textbf{0.593} $\pm$ 0.008\\
& 3 & 0.279 $\pm$ 0.025 & 0.246 $\pm$ 0.136 & 0.257 $\pm$ 0.112 & 0.242 $\pm$ 0.146 & 0.238 $\pm$ 0.108 & 0.316 $\pm$ 0.026 & 0.314 $\pm$ 0.114 & \underline{0.328} $\pm$ 0.024 & \textbf{0.518} $\pm$ 0.009\\
& 4 & 0.242 $\pm$ 0.021 & 0.188 $\pm$ 0.114 & 0.182 $\pm$ 0.118 & 0.212 $\pm$ 0.130 & 0.202 $\pm$ 0.101 & 0.243 $\pm$ 0.009 & 0.248 $\pm$ 0.109 & \underline{0.263} $\pm$ 0.026 & \textbf{0.460} $\pm$ 0.011\\
& 5 & 0.208 $\pm$ 0.019 & 0.148 $\pm$ 0.096 & 0.133 $\pm$ 0.113 & 0.187 $\pm$ 0.114 & 0.172 $\pm$ 0.095 & 0.188 $\pm$ 0.032 & 0.189 $\pm$ 0.096 & \underline{0.211} $\pm$ 0.029 & \textbf{0.407} $\pm$ 0.012\\
& 6 & \underline{0.178} $\pm$ 0.019 & 0.118 $\pm$ 0.079 & 0.097 $\pm$ 0.094 & 0.165 $\pm$ 0.101 & 0.155 $\pm$ 0.846 & 0.141 $\pm$ 0.022 & 0.144 $\pm$ 0.075 & 0.171 $\pm$ 0.030 & \textbf{0.358} $\pm$ 0.011\\
\cmidrule(lr){2-11}
 & Avg. & 0.265 $\pm$ 0.025 & 0.249 $\pm$ 0.133 & 0.269 $\pm$ 0.100 & 0.235 $\pm$ 0.141 & 0.225 $\pm$ 0.100 & 0.318 $\pm$ 0.018 & 0.295 $\pm$ 0.113 & \underline{0.326} $\pm$ 0.022 & \textbf{0.505} $\pm$ 0.009\\

\midrule

\multirow{7}{*}{
\begin{tabular}{c}
F1 score \\
Sev. 4 \\
($> 75 \mu g / m^{3}$)
\end{tabular}
}
& 1 & 0.530 $\pm$ 0.039 & 0.610 $\pm$ 0.212 & \underline{0.717} $\pm$ 0.057 & 0.470 $\pm$ 0.203 & 0.464 $\pm$ 0.130 & 0.742 $\pm$ 0.007 & 0.646 $\pm$ 0.153 & 0.716 $\pm$ 0.009 & \textbf{0.821} $\pm$ 0.004\\
& 2 & 0.487 $\pm$ 0.036 & 0.488 $\pm$ 0.201 & 0.548 $\pm$ 0.095 & 0.420 $\pm$ 0.191 & 0.420 $\pm$ 0.136 & \underline{0.601} $\pm$ 0.011 & 0.552 $\pm$ 0.137 & 0.597 $\pm$ 0.014 & \textbf{0.745} $\pm$ 0.006\\
& 3 & 0.436 $\pm$ 0.031& 0.381 $\pm$ 0.185 & 0.401 $\pm$ 0.136 & 0.376 $\pm$ 0.179 & 0.376 $\pm$ 0.149 & 0.480 $\pm$ 0.030 & 0.470 $\pm$ 0.139 & \underline{0.494} $\pm$ 0.027 & \textbf{0.683} $\pm$ 0.008\\
& 4 & 0.389 $\pm$ 0.028 & 0.306 $\pm$ 0.170 & 0.297 $\pm$ 0.162 & 0.338 $\pm$ 0.167 & 0.327 $\pm$ 0.148 & 0.391 $\pm$ 0.011 & 0.388 $\pm$ 0.146 & \underline{0.416} $\pm$ 0.033 & \textbf{0.630} $\pm$ 0.011\\
& 5 & 0.344 $\pm$ 0.026 & 0.249 $\pm$ 0.152 & 0.224 $\pm$ 0.168 & 0.305 $\pm$ 0.154 & 0.286 $\pm$ 0.146 & 0.316 $\pm$ 0.045 & 0.310 $\pm$ 0.140 & \underline{0.347} $\pm$ 0.038 & \textbf{0.579} $\pm$ 0.012\\
& 6 & \underline{0.302} $\pm$ 0.027 & 0.205 $\pm$ 0.132 & 0.169 $\pm$ 0.150 & 0.276 $\pm$ 0.142 & 0.262 $\pm$ 0.132 & 0.247 $\pm$ 0.033 & 0.247 $\pm$ 0.117 & 0.291 $\pm$ 0.043 & \textbf{0.528} $\pm$ 0.012\\
\cmidrule(lr){2-11}
 & Avg. & 0.415 $\pm$ 0.031 & 0.373 $\pm$ 0.175 & 0.393 $\pm$ 0.128 & 0.364 $\pm$ 0.173 & 0.356 $\pm$ 0.140 & 0.463 $\pm$ 0.023 & 0.435 $\pm$ 0.139 & \underline{0.477} $\pm$ 0.027 & \textbf{0.664} $\pm$ 0.009\\

\bottomrule
\end{tabular}
}
\end{minipage}
\end{center}
\end{table*}

\begin{table*}[t]
\centering
\captionsetup{font=small}
\begin{center}
\begin{minipage}{\textwidth}
\caption{
Performance on the test set evaluated using regression metrics (RMSE and MAE, where lower values indicate better performance). 
Results are reported as mean $\pm$ standard deviation over three random seeds.
\method performs best across all lead times.
In each setting, the best and the second-best performances are in \textbf{bold} and \underline{underlined}.}
\label{tab:res_reg}
\setlength{\tabcolsep}{2pt}
\setlength{\aboverulesep}{0.5ex}   
\setlength{\belowrulesep}{0.5ex}   
\resizebox{\textwidth}{!}{
\begin{tabular}{c|c|cccccccc|c}
\toprule
Metric
& Lead time
& ASOC+
& CrossViViT-MS
& LSTM
& Transformer 
& TimesNet
& TimeMixer
& AirFormer 
& GNN-LSTM
& \textbf{\method}\\

\midrule

\multirow{7}{*}{RMSE}
& 1 & 4.944 $\pm$ 0.012 & 5.121 $\pm$ 0.204 & \underline{4.826} $\pm$ 0.210 & 7.055 $\pm$ 1.479 & 7.713 $\pm$ 0.061 & 5.081 $\pm$ 0.103 & 5.470 $\pm$ 0.166 & 5.126 $\pm$ 0.055 & \textbf{4.008} $\pm$ 0.013\\
& 2 & 6.795 $\pm$ 0.015 & 6.615 $\pm$ 0.071 & \underline{6.480} $\pm$ 0.251 & 7.921 $\pm$ 1.236 & 8.097 $\pm$ 0.034 & 6.601 $\pm$ 0.167 & 6.735 $\pm$ 0.147 & 6.581 $\pm$ 0.018 & \textbf{5.201} $\pm$ 0.027\\
& 3 & 8.132 $\pm$ 0.016 & 7.790 $\pm$ 0.071 & 7.761 $\pm$ 0.337 & 8.669 $\pm$ 1.020 & 8.545 $\pm$ 0.005 & 7.910 $\pm$ 0.242 & \underline{7.693} $\pm$ 0.269 & 7.695 $\pm$ 0.071 & \textbf{6.134} $\pm$ 0.033\\
& 4 & 9.176 $\pm$ 0.016 & 8.688 $\pm$ 0.164 & 8.763 $\pm$ 0.428 & 9.319 $\pm$ 0.825 & 9.105 $\pm$ 0.044 & 8.600 $\pm$ 0.190 & \underline{8.588} $\pm$ 0.352 & 8.593 $\pm$ 0.112 & \textbf{6.920} $\pm$ 0.041\\
& 5 & 10.033 $\pm$ 0.015 & 9.404 $\pm$ 0.248 & 9.606 $\pm$ 0.527 & 9.893 $\pm$ 0.647 & 9.615 $\pm$ 0.101 & 9.444 $\pm$ 0.199 & \underline{9.301} $\pm$ 0.391 & 9.378 $\pm$ 0.137 & \textbf{7.613} $\pm$ 0.050\\
& 6 & 10.734 $\pm$ 0.008 & 9.949 $\pm$ 0.295 & 10.288 $\pm$ 0.613 & 10.394 $\pm$ 0.498 & 10.071 $\pm$ 0.229 & \underline{9.850} $\pm$ 0.191 & 9.939 $\pm$ 0.499 & 10.077 $\pm$ 0.149 & \textbf{8.231} $\pm$ 0.067\\
\cmidrule(lr){2-11}
& Avg. & 8.303 $\pm$ 0.014 & 7.928 $\pm$ 0.175 & 7.954 $\pm$ 0.394 & 8.875 $\pm$ 0.951 & 8.858 $\pm$ 0.079 & 7.914 $\pm$ 0.182 & 7.949 $\pm$ 0.304 & \underline{7.908} $\pm$ 0.090 & \textbf{6.351} $\pm$ 0.037\\

\midrule

\multirow{7}{*}{MAE}
& 1 & 3.253 $\pm$ 0.001 & 3.332 $\pm$ 0.109 & \underline{3.221} $\pm$ 0.149 & 4.498 $\pm$ 0.903 & 5.381 $\pm$ 0.145 & 3.402 $\pm$ 0.062 & 3.905 $\pm$ 0.153 & 3.409 $\pm$ 0.008 & \textbf{2.728} $\pm$ 0.007\\
& 2 & 4.394 $\pm$ 0.002 & 4.249 $\pm$ 0.071 & \underline{4.214} $\pm$ 0.163 & 5.085 $\pm$ 0.792 & 5.618 $\pm$ 0.132 & 4.352 $\pm$ 0.103 & 4.672 $\pm$ 0.176 & 4.308 $\pm$ 0.045 & \textbf{3.445} $\pm$ 0.011\\
& 3 & 5.228 $\pm$ 0.003 & \underline{4.964} $\pm$ 0.044 & 5.010 $\pm$ 0.217 & 5.591 $\pm$ 0.688 & 5.893 $\pm$ 0.154 & 5.198 $\pm$ 0.186 & 5.233 $\pm$ 0.252 & 5.010 $\pm$ 0.086 & \textbf{4.000} $\pm$ 0.014\\
& 4 & 5.896 $\pm$ 0.004 & \underline{5.524} $\pm$ 0.022 & 5.647 $\pm$ 0.278 & 6.036 $\pm$ 0.586 & 6.245 $\pm$ 0.211 & 5.691 $\pm$ 0.115 & 5.773 $\pm$ 0.320 & 5.586 $\pm$ 0.124 & \textbf{4.474} $\pm$ 0.017\\
& 5 & 6.454 $\pm$ 0.004 & \underline{5.983} $\pm$ 0.027 & 6.178 $\pm$ 0.331 & 6.434 $\pm$ 0.490 & 6.568 $\pm$ 0.253 & 6.264 $\pm$ 0.151 & 6.232 $\pm$ 0.339 & 6.099 $\pm$ 0.160 & \textbf{4.898} $\pm$ 0.018\\
& 6 & 6.917 $\pm$ 0.002 & \underline{6.354} $\pm$ 0.042 & 6.607 $\pm$ 0.369 & 6.785 $\pm$ 0.409 & 6.884 $\pm$ 0.333 & 6.506 $\pm$ 0.137 & 6.631 $\pm$ 0.427 & 6.569 $\pm$ 0.196 & \textbf{5.277} $\pm$ 0.024\\
\cmidrule(lr){2-11}
 & Avg. & 5.357 $\pm$ 0.003 & \underline{5.068} $\pm$ 0.053 & 5.146 $\pm$ 0.251 & 5.738 $\pm$ 0.645 & 6.098 $\pm$ 0.205 & 5.236 $\pm$ 0.126 & 5.408 $\pm$ 0.278 & 5.163 $\pm$ 0.103 & \textbf{4.137} $\pm$ 0.015\\

\bottomrule
\end{tabular}
}
\end{minipage}
\end{center}
\end{table*}

\setlength{\tabcolsep}{3.0pt} 
\begin{table*}[!t]
\centering
\captionsetup{font=small}
\begin{center}
\begin{minipage}{\textwidth}
\caption{Performance on the test set in terms of extra metrics. 
Results are reported as mean $\pm$ standard deviation over three random seeds.
For metrics with an upward arrow ($\uparrow$), higher values indicate better performance, whereas for those with a downward arrow ($\downarrow$), lower values are preferable.
In each setting, the best and the second-best performances are in \textbf{bold} and \underline{underlined}.}
\label{tab:res_global}%
\setlength{\tabcolsep}{2pt}
\setlength{\aboverulesep}{0.5ex}   
\setlength{\belowrulesep}{0.5ex}   
\resizebox{\textwidth}{!}{
\begin{tabular}{c|c|c|c|c|c|c|c|c|c|c}
\toprule
\multicolumn{2}{c|}{Metric} & ASOC+ & CrossViViT-MS & LSTM & Transformer & TimesNet & TimeMixer & AirFormer & GNN-LSTM & \textbf{\method}\\

\midrule
\multirow[c]{4}{*}{\textbf{Class.}} 
& ACC ($\uparrow$) & 0.747 $\pm$ 0.003 & 0.766 $\pm$ 0.010 & 0.766 $\pm$ 0.010 & 0.740 $\pm$ 0.028 & 0.713 $\pm$ 0.011 & 0.759 $\pm$ 0.005 & 0.765 $\pm$ 0.011 & \underline{0.774} $\pm$ 0.010 & \textbf{0.810} $\pm$ 0.001\\
& POD ($\uparrow$) & 0.600 $\pm$ 0.021 & 0.601 $\pm$ 0.003 & 0.568 $\pm$ 0.051 & 0.564 $\pm$ 0.081 & 0.643 $\pm$ 0.049 & 0.604 $\pm$ 0.019 & 0.573 $\pm$ 0.045 & \underline{0.653} $\pm$ 0.009 & \textbf{0.733} $\pm$ 0.006\\
& FAR ($\downarrow$) & 0.250 $\pm$ 0.009 & 0.224 $\pm$ 0.028 & 0.212 $\pm$ 0.007 & 0.280 $\pm$ 0.046 & 0.327 $\pm$ 0.039 & 0.234 $\pm$ 0.002 & \textbf{0.139} $\pm$ 0.030 & 0.258 $\pm$ 0.009 & \underline{0.200} $\pm$ 0.008\\
& F1 ($\uparrow$) & 0.666 $\pm$ 0.010  & 0.677 $\pm$ 0.009 & 0.659 $\pm$ 0.036 & 0.631 $\pm$ 0.058 & 0.656 $\pm$ 0.008 & 0.676 $\pm$ 0.013 & 0.687 $\pm$ 0.024 & \underline{0.695} $\pm$ 0.003 & \textbf{0.765} $\pm$ 0.001\\
\midrule
\multirow[c]{3}{*}{\textbf{Reg.}} 
& RMSE ($\downarrow$) & 8.392 $\pm$ 0.016 & 8.099 $\pm$ 0.117 & 8.168 $\pm$ 0.410 & 8.956 $\pm$ 0.890 & 8.896 $\pm$ 0.072 & 8.083 $\pm$ 0.171 & 8.093 $\pm$ 0.313 & \underline{8.040} $\pm$ 0.083 & \textbf{6.510} $\pm$ 0.040\\
& NME ($\downarrow$) & 29.439 $\pm$ 0.269 & \underline{27.237} $\pm$ 0.176 & 27.665 $\pm$ 1.333 & 30.850 $\pm$ 3.456 & 32.786 $\pm$ 1.088 & 28.146 $\pm$ 0.618 & 29.072 $\pm$ 1.480 & 27.625 $\pm$ 0.519 & \textbf{22.240} $\pm$ 0.080\\
& $\rho$ ($\uparrow$) & 0.826 $\pm$ 0.001 & 0.842 $\pm$ 0.008 & 0.838 $\pm$ 0.016 & 0.796 $\pm$ 0.043 & 0.804 $\pm$ 0.002 & 0.838 $\pm$ 0.007 & \underline{0.875} $\pm$ 0.001 & 0.840 $\pm$ 0.004 & \textbf{0.900} $\pm$ 0.002\\
\bottomrule
\end{tabular}
}

\end{minipage}
\end{center}
\end{table*}

\section{Detailed Numerical Results of Ablation Study}
\label{appendix:ablation}

Tables~\ref{tab:abl_class} and~\ref{tab:abl_reg} report the detailed numerical results of the ablation study in terms of classification and regression metrics, respectively. 
As discussed in Section V-C, \method achieves the best overall performance, showing the effectiveness of its key components. 

\setlength{\tabcolsep}{3.0pt} 
\begin{table*}[!t]
\begin{center}
\begin{adjustbox}{max width=\textwidth}
\begin{minipage}{\textwidth}
\centering
\caption{Ablation study results based on classification metrics (CSI and F1, where higher values indicate better performance). 
Results are reported as mean $\pm$ standard deviation over three random seeds.
In each setting, the best and second-best performances are in \textbf{bold} and \underline{underlined}.}
\label{tab:abl_class}%
\setlength{\tabcolsep}{2pt}
\setlength{\aboverulesep}{0.5ex}   
\setlength{\belowrulesep}{0.5ex}   
\resizebox{\textwidth}{!}{
\begin{tabular}{c|c|ccccccc|c}
\hline
\toprule
Metric
& Lead time
& w/o Sat.
& w/o Dec.
& w/o LN
& w/o Curr.
& w/o HP
& w/o HP+Under
& w/o HP+Over
& \textbf{\method (Proposed)}\\
\midrule
\multirow{7}{*}{
\begin{tabular}{c}
CSI score \\
Sev. 2 or worse \\
($> 15 \mu g / m^{3}$)
\end{tabular}
}
& 1 & \underline{0.821} $\pm$ 0.001 & 0.819 $\pm$ 0.000 & 0.821 $\pm$ 0.001 & 0.816 $\pm$ 0.000 & 0.818 $\pm$ 0.001 & 0.801 $\pm$ 0.002 & 0.815 $\pm$ 0.001 & \textbf{0.822} $\pm$ 0.000\\
& 2 & 0.786 $\pm$ 0.001 & 0.781 $\pm$ 0.001 & \underline{0.786} $\pm$ 0.001 & 0.780 $\pm$ 0.000 & 0.783 $\pm$ 0.002 & 0.760 $\pm$ 0.003 & 0.781 $\pm$ 0.001 & \textbf{0.786} $\pm$ 0.000\\
& 3 & \underline{0.757} $\pm$ 0.002 & 0.752 $\pm$ 0.002 & \textbf{0.758} $\pm$ 0.001 & 0.751 $\pm$ 0.001 & 0.755 $\pm$ 0.002 & 0.729 $\pm$ 0.003 & 0.753 $\pm$ 0.002 & 0.757 $\pm$ 0.000\\
& 4 & \underline{0.733} $\pm$ 0.002 & 0.726 $\pm$ 0.003 & \textbf{0.734} $\pm$ 0.001 & 0.726 $\pm$ 0.001 & 0.731 $\pm$ 0.003 & 0.704 $\pm$ 0.003 & 0.729 $\pm$ 0.003 & 0.732 $\pm$ 0.001\\
& 5 & \underline{0.712} $\pm$ 0.003 & 0.702 $\pm$ 0.003 & \textbf{0.713} $\pm$ 0.002 & 0.704 $\pm$ 0.001 & 0.709 $\pm$ 0.004 & 0.682 $\pm$ 0.003 & 0.707 $\pm$ 0.004 & 0.709 $\pm$ 0.001\\
& 6 & \underline{0.693} $\pm$ 0.003 & 0.681 $\pm$ 0.004 & \textbf{0.693} $\pm$ 0.002 & 0.684 $\pm$ 0.002 & 0.690 $\pm$ 0.005 & 0.661 $\pm$ 0.005 & 0.688 $\pm$ 0.005 & 0.689 $\pm$ 0.001\\
\cmidrule(lr){2-10}
 & Avg. & \underline{0.751} $\pm$ 0.002 & 0.743 $\pm$ 0.002 & \textbf{0.751} $\pm$ 0.001 & 0.743 $\pm$ 0.001 & 0.748 $\pm$ 0.003 & 0.723 $\pm$ 0.003 & 0.746 $\pm$ 0.002 & 0.749 $\pm$ 0.000\\

\midrule
\multirow{7}{*}{
\begin{tabular}{c}
F1 score \\
Sev. 2 or worse \\
($> 15 \mu g / m^{3}$)
\end{tabular}
}
& 1 & \underline{0.902} $\pm$ 0.000 & 0.900 $\pm$ 0.000 & 0.901 $\pm$ 0.001 & 0.899 $\pm$ 0.000 & 0.900 $\pm$ 0.001 & 0.889 $\pm$ 0.001 & 0.898 $\pm$ 0.001 & \textbf{0.902} $\pm$ 0.000\\
& 2 & 0.880 $\pm$ 0.001 & 0.877 $\pm$ 0.001 & \underline{0.880} $\pm$ 0.000 & 0.876 $\pm$ 0.000 & 0.878 $\pm$ 0.001 & 0.864 $\pm$ 0.002 & 0.877 $\pm$ 0.001 & \textbf{0.880} $\pm$ 0.000\\
& 3 & \underline{0.862} $\pm$ 0.001 & 0.858 $\pm$ 0.001 & \textbf{0.862} $\pm$ 0.001 & 0.858 $\pm$ 0.000 & 0.861 $\pm$ 0.001 & 0.843 $\pm$ 0.002 & 0.859 $\pm$ 0.001 & 0.862 $\pm$ 0.000\\
& 4 & \underline{0.846} $\pm$ 0.002 & 0.841 $\pm$ 0.002 & \textbf{0.847} $\pm$ 0.001 & 0.841 $\pm$ 0.001 & 0.845 $\pm$ 0.002 & 0.826 $\pm$ 0.002 & 0.843 $\pm$ 0.002 & 0.845 $\pm$ 0.000\\
& 5 & \underline{0.832} $\pm$ 0.002 & 0.825 $\pm$ 0.002 & \textbf{0.833} $\pm$ 0.001 & 0.826 $\pm$ 0.001 & 0.830 $\pm$ 0.003 & 0.811 $\pm$ 0.002 & 0.829 $\pm$ 0.003 & 0.830 $\pm$ 0.001\\
& 6 & \underline{0.819} $\pm$ 0.002 & 0.810 $\pm$ 0.003 & \textbf{0.819} $\pm$ 0.001 & 0.812 $\pm$ 0.001 & 0.816 $\pm$ 0.003 & 0.796 $\pm$ 0.004 & 0.815 $\pm$ 0.003 & 0.816 $\pm$ 0.001\\
\cmidrule(lr){2-10}
 & Avg. & \underline{0.857} $\pm$ 0.001 & 0.852 $\pm$ 0.002 & \textbf{0.857} $\pm$ 0.001 & 0.852 $\pm$ 0.001 & 0.855 $\pm$ 0.002 & 0.838 $\pm$ 0.002 & 0.854 $\pm$ 0.002 & 0.856 $\pm$ 0.000\\

\midrule

\multirow{7}{*}{
\begin{tabular}{c}
CSI score \\
Sev. 3 or worse \\
($> 35 \mu g / m^{3}$)
\end{tabular}
}
& 1 & \underline{0.755} $\pm$ 0.002 & 0.749 $\pm$ 0.001 & 0.753 $\pm$ 0.001 & 0.746 $\pm$ 0.001 & 0.749 $\pm$ 0.001 & 0.720 $\pm$ 0.002 & 0.733 $\pm$ 0.002 & \textbf{0.755} $\pm$ 0.001\\
& 2 & \underline{0.683} $\pm$ 0.003 & 0.673 $\pm$ 0.002 & 0.682 $\pm$ 0.003 & 0.671 $\pm$ 0.002 & 0.676 $\pm$ 0.001 & 0.635 $\pm$ 0.002 & 0.657 $\pm$ 0.003 & \textbf{0.684} $\pm$ 0.002\\
& 3 & \underline{0.630} $\pm$ 0.004 & 0.620 $\pm$ 0.002 & 0.629 $\pm$ 0.002 & 0.618 $\pm$ 0.003 & 0.623 $\pm$ 0.001 & 0.572 $\pm$ 0.002 & 0.603 $\pm$ 0.004 & \textbf{0.631} $\pm$ 0.002\\
& 4 & \underline{0.586} $\pm$ 0.005 & 0.577 $\pm$ 0.002 & 0.586 $\pm$ 0.002 & 0.577 $\pm$ 0.002 & 0.580 $\pm$ 0.003 & 0.528 $\pm$ 0.002 & 0.560 $\pm$ 0.004 & \textbf{0.588} $\pm$ 0.002\\
& 5 & 0.549 $\pm$ 0.007 & 0.539 $\pm$ 0.003 & \underline{0.549} $\pm$ 0.004 & 0.541 $\pm$ 0.002 & 0.541 $\pm$ 0.004 & 0.494 $\pm$ 0.004 & 0.524 $\pm$ 0.004 & \textbf{0.551} $\pm$ 0.002\\
& 6 & \underline{0.517} $\pm$ 0.007 & 0.507 $\pm$ 0.004 & 0.517 $\pm$ 0.007 & 0.510 $\pm$ 0.002 & 0.506 $\pm$ 0.004 & 0.466 $\pm$ 0.006 & 0.491 $\pm$ 0.005 & \textbf{0.519} $\pm$ 0.001\\
\cmidrule(lr){2-10}
 & Avg. & \underline{0.620} $\pm$ 0.005 & 0.611 $\pm$ 0.002 & 0.619 $\pm$ 0.001 & 0.610 $\pm$ 0.001 & 0.612 $\pm$ 0.002 & 0.569 $\pm$ 0.003 & 0.594 $\pm$ 0.004 & \textbf{0.621} $\pm$ 0.001\\

\midrule
\multirow{7}{*}{
\begin{tabular}{c}
F1 score \\
Sev. 3 or worse \\
($> 35 \mu g / m^{3}$)
\end{tabular}
}
& 1 & \underline{0.860} $\pm$ 0.001 & 0.856 $\pm$ 0.000 & 0.859 $\pm$ 0.001 & 0.854 $\pm$ 0.001 & 0.857 $\pm$ 0.000 & 0.837 $\pm$ 0.002 & 0.846 $\pm$ 0.001 & \textbf{0.861} $\pm$ 0.001\\
& 2 & \underline{0.812} $\pm$ 0.002 & 0.804 $\pm$ 0.001 & 0.811 $\pm$ 0.002 & 0.803 $\pm$ 0.002 & 0.807 $\pm$ 0.001 & 0.777 $\pm$ 0.002 & 0.793 $\pm$ 0.002 & \textbf{0.812} $\pm$ 0.001\\
& 3 & \underline{0.773} $\pm$ 0.003 & 0.766 $\pm$ 0.001 & 0.772 $\pm$ 0.001 & 0.764 $\pm$ 0.002 & 0.768 $\pm$ 0.001 & 0.728 $\pm$ 0.002 & 0.752 $\pm$ 0.003 & \textbf{0.774} $\pm$ 0.001\\
& 4 & \underline{0.739} $\pm$ 0.004 & 0.732 $\pm$ 0.001 & 0.739 $\pm$ 0.002 & 0.731 $\pm$ 0.002 & 0.734 $\pm$ 0.002 & 0.691 $\pm$ 0.002 & 0.718 $\pm$ 0.003 & \textbf{0.741} $\pm$ 0.001\\
& 5 & 0.709 $\pm$ 0.006 & 0.700 $\pm$ 0.002 & \underline{0.709} $\pm$ 0.004 & 0.702 $\pm$ 0.002 & 0.702 $\pm$ 0.003 & 0.661 $\pm$ 0.004 & 0.687 $\pm$ 0.004 & \textbf{0.711} $\pm$ 0.001\\
& 6 & \underline{0.682} $\pm$ 0.006 & 0.673 $\pm$ 0.003 & 0.681 $\pm$ 0.006 & 0.675 $\pm$ 0.002 & 0.672 $\pm$ 0.004 & 0.636 $\pm$ 0.006 & 0.659 $\pm$ 0.005 & \textbf{0.683} $\pm$ 0.001\\
\cmidrule(lr){2-10}
 & Avg. & \underline{0.762} $\pm$ 0.004 & 0.755 $\pm$ 0.002 & 0.762 $\pm$ 0.001 & 0.755 $\pm$ 0.001 & 0.757 $\pm$ 0.002 & 0.722 $\pm$ 0.003 & 0.742 $\pm$ 0.003 & \textbf{0.764} $\pm$ 0.001\\

\midrule

\multirow{7}{*}{
\begin{tabular}{c}
CSI score \\
Sev. 4 \\
($> 75 \mu g / m^{3}$)
\end{tabular}
}
& 1 & \underline{0.694} $\pm$ 0.004 & 0.682 $\pm$ 0.004 & 0.682 $\pm$ 0.005 & 0.681 $\pm$ 0.004 & 0.671 $\pm$ 0.007 & 0.595 $\pm$ 0.011 & 0.590 $\pm$ 0.010 & \textbf{0.696} $\pm$ 0.005\\
& 2 & \underline{0.592} $\pm$ 0.005 & 0.572 $\pm$ 0.004 & 0.574 $\pm$ 0.008 & 0.574 $\pm$ 0.006 & 0.557 $\pm$ 0.003 & 0.462 $\pm$ 0.013 & 0.460 $\pm$ 0.008 & \textbf{0.593} $\pm$ 0.008\\
& 3 & \underline{0.512} $\pm$ 0.008 & 0.498 $\pm$ 0.005 & 0.490 $\pm$ 0.013 & 0.495 $\pm$ 0.005 & 0.471 $\pm$ 0.007 & 0.366 $\pm$ 0.016 & 0.383 $\pm$ 0.009 & \textbf{0.518} $\pm$ 0.009\\
& 4 & \underline{0.446} $\pm$ 0.012 & 0.439 $\pm$ 0.006 & 0.422 $\pm$ 0.020 & 0.433 $\pm$ 0.005 & 0.402 $\pm$ 0.014 & 0.304 $\pm$ 0.018 & 0.329 $\pm$ 0.008 & \textbf{0.460} $\pm$ 0.011\\
& 5 & \underline{0.391} $\pm$ 0.016 & 0.385 $\pm$ 0.010 & 0.369 $\pm$ 0.021 & 0.377 $\pm$ 0.006 & 0.339 $\pm$ 0.016 & 0.259 $\pm$ 0.017 & 0.286 $\pm$ 0.010 & \textbf{0.407} $\pm$ 0.012\\
& 6 & \underline{0.344} $\pm$ 0.018 & 0.332 $\pm$ 0.016 & 0.323 $\pm$ 0.023 & 0.326 $\pm$ 0.007 & 0.282 $\pm$ 0.016 & 0.226 $\pm$ 0.016 & 0.248 $\pm$ 0.012 & \textbf{0.358} $\pm$ 0.011\\
\cmidrule(lr){2-10}
 & Avg. & \underline{0.497} $\pm$ 0.010 & 0.485 $\pm$ 0.006 & 0.476 $\pm$ 0.014 & 0.481 $\pm$ 0.005 & 0.453 $\pm$ 0.009 & 0.369 $\pm$ 0.014 & 0.383 $\pm$ 0.008 & \textbf{0.505} $\pm$ 0.009\\

\midrule

\multirow{7}{*}{
\begin{tabular}{c}
F1 score \\
Sev. 4 \\
($> 75 \mu g / m^{3}$)
\end{tabular}
}
& 1 & \underline{0.820} $\pm$ 0.003 & 0.811 $\pm$ 0.003 & 0.811 $\pm$ 0.003 & 0.810 $\pm$ 0.003 & 0.803 $\pm$ 0.005 & 0.746 $\pm$ 0.009 & 0.742 $\pm$ 0.008 & \textbf{0.821} $\pm$ 0.004\\
& 2 & \underline{0.744} $\pm$ 0.004 & 0.728 $\pm$ 0.003 & 0.729 $\pm$ 0.007 & 0.729 $\pm$ 0.005 & 0.716 $\pm$ 0.002 & 0.632 $\pm$ 0.012 & 0.630 $\pm$ 0.007 & \textbf{0.745} $\pm$ 0.006\\
& 3 & \underline{0.677} $\pm$ 0.007 & 0.665 $\pm$ 0.004 & 0.657 $\pm$ 0.012 & 0.663 $\pm$ 0.004 & 0.640 $\pm$ 0.006 & 0.536 $\pm$ 0.017 & 0.554 $\pm$ 0.009 & \textbf{0.683} $\pm$ 0.008\\
& 4 & \underline{0.617} $\pm$ 0.011 & 0.611 $\pm$ 0.006 & 0.594 $\pm$ 0.020 & 0.604 $\pm$ 0.005 & 0.573 $\pm$ 0.014 & 0.466 $\pm$ 0.021 & 0.495 $\pm$ 0.009 & \textbf{0.630} $\pm$ 0.011\\
& 5 & \underline{0.562} $\pm$ 0.016 & 0.556 $\pm$ 0.010 & 0.539 $\pm$ 0.023 & 0.547 $\pm$ 0.006 & 0.506 $\pm$ 0.018 & 0.411 $\pm$ 0.021 & 0.445 $\pm$ 0.012 & \textbf{0.579} $\pm$ 0.012\\
& 6 & \underline{0.511} $\pm$ 0.020 & 0.499 $\pm$ 0.018 & 0.488 $\pm$ 0.026 & 0.492 $\pm$ 0.008 & 0.439 $\pm$ 0.019 & 0.368 $\pm$ 0.021 & 0.397 $\pm$ 0.016 & \textbf{0.528} $\pm$ 0.012\\
\cmidrule(lr){2-10}
 & Avg. & \underline{0.655} $\pm$ 0.010 & 0.645 $\pm$ 0.007 & 0.636 $\pm$ 0.014 & 0.641 $\pm$ 0.005 & 0.613 $\pm$ 0.010 & 0.526 $\pm$ 0.016 & 0.544 $\pm$ 0.009 & \textbf{0.664} $\pm$ 0.009\\

\bottomrule
\end{tabular}
}
\end{minipage}

\end{adjustbox}
\end{center}
\end{table*}

\setlength{\tabcolsep}{3.0pt} 
\begin{table*}[!t]
\begin{center}
\begin{adjustbox}{max width=\textwidth}
\begin{minipage}{\textwidth}
\centering
\caption{Ablation study results based on regression metrics (RMSE and MAE, where lower values indicate better performance). 
Results are reported as mean $\pm$ standard deviation over three random seeds.
In each setting, the best and the second-best performances are in \textbf{bold} and \underline{underlined}.}
\label{tab:abl_reg}
\setlength{\tabcolsep}{2pt}
\setlength{\aboverulesep}{0.5ex}   
\setlength{\belowrulesep}{0.5ex}   
\resizebox{\textwidth}{!}{
\begin{tabular}{c|c|ccccccc|c}
\toprule
Metric
& Lead time
& w/o Sat.
& w/o Dec.
& w/o LN
& w/o Curr.
& w/o HP
& w/o HP+Under
& w/o HP+Over
& \textbf{\method (Proposed)}\\

\midrule                                       
\multirow{7}{*}{RMSE}
& 1 & \underline{4.014} $\pm$ 0.016 & 4.106 $\pm$ 0.009 & 4.063 $\pm$ 0.024 & 4.167 $\pm$ 0.017 & 4.133 $\pm$ 0.036 & 4.635 $\pm$ 0.006 & 4.487 $\pm$ 0.050 & \textbf{4.008} $\pm$ 0.013\\
& 2 & \underline{5.217} $\pm$ 0.022 & 5.361 $\pm$ 0.035 & 5.225 $\pm$ 0.027 & 5.389 $\pm$ 0.014 & 5.358 $\pm$ 0.039 & 6.055 $\pm$ 0.036 & 5.776 $\pm$ 0.047 & \textbf{5.201} $\pm$ 0.027\\
& 3 & 6.160 $\pm$ 0.024 & 6.307 $\pm$ 0.057 & \underline{6.144} $\pm$ 0.024 & 6.329 $\pm$ 0.029 & 6.306 $\pm$ 0.044 & 7.133 $\pm$ 0.079 & 6.708 $\pm$ 0.046 & \textbf{6.134} $\pm$ 0.033\\
& 4 & 6.964 $\pm$ 0.030 & 7.109 $\pm$ 0.076 & \textbf{6.918} $\pm$ 0.038 & 7.137 $\pm$ 0.054 & 7.087 $\pm$ 0.040 & 7.993 $\pm$ 0.136 & 7.457 $\pm$ 0.063 & \underline{6.920} $\pm$ 0.041\\
& 5 & 7.673 $\pm$ 0.046 & 7.841 $\pm$ 0.103 & \textbf{7.576} $\pm$ 0.046 & 7.854 $\pm$ 0.085 & 7.749 $\pm$ 0.025 & 8.710 $\pm$ 0.180 & 8.093 $\pm$ 0.095 & \underline{7.613} $\pm$ 0.050\\
& 6 & 8.287 $\pm$ 0.062 & 8.488 $\pm$ 0.126 & \textbf{8.171} $\pm$ 0.038 & 8.471 $\pm$ 0.115 & 8.333 $\pm$ 0.021 & 9.296 $\pm$ 0.194 & 8.656 $\pm$ 0.145 & \underline{8.231} $\pm$ 0.067\\
\cmidrule(lr){2-10}
 & Avg. & 6.386 $\pm$ 0.033 & 6.535 $\pm$ 0.067 & \textbf{6.349} $\pm$ 0.016 & 6.558 $\pm$ 0.048 & 6.494 $\pm$ 0.026 & 7.304 $\pm$ 0.103 & 6.863 $\pm$ 0.074 & \underline{6.351} $\pm$ 0.037\\
\midrule

\multirow{7}{*}{MAE}
& 1 & \underline{2.734} $\pm$ 0.011 & 2.782 $\pm$ 0.008 & 2.769 $\pm$ 0.026 & 2.829 $\pm$ 0.009 & 2.820 $\pm$ 0.021 & 3.175 $\pm$ 0.021 & 2.967 $\pm$ 0.014 & \textbf{2.728} $\pm$ 0.007\\
& 2 & \underline{3.458} $\pm$ 0.015 & 3.543 $\pm$ 0.026 & 3.468 $\pm$ 0.022 & 3.567 $\pm$ 0.004 & 3.546 $\pm$ 0.028 & 4.028 $\pm$ 0.059 & 3.713 $\pm$ 0.017 & \textbf{3.445} $\pm$ 0.011\\
& 3 & 4.017 $\pm$ 0.019 & 4.118 $\pm$ 0.039 & \textbf{3.999} $\pm$ 0.026 & 4.129 $\pm$ 0.012 & 4.103 $\pm$ 0.034 & 4.689 $\pm$ 0.083 & 4.273 $\pm$ 0.022 & \underline{4.000} $\pm$ 0.014\\
& 4 & 4.495 $\pm$ 0.020 & 4.618 $\pm$ 0.052 & \textbf{4.444} $\pm$ 0.025 & 4.610 $\pm$ 0.029 & 4.574 $\pm$ 0.036 & 5.213 $\pm$ 0.102 & 4.745 $\pm$ 0.034 & \underline{4.474} $\pm$ 0.017\\
& 5 & 4.922 $\pm$ 0.026 & 5.077 $\pm$ 0.066 & \textbf{4.838} $\pm$ 0.030 & 5.039 $\pm$ 0.048 & 4.990 $\pm$ 0.036 & 5.656 $\pm$ 0.115 & 5.161 $\pm$ 0.053 & \underline{4.898} $\pm$ 0.018\\
& 6 & 5.297 $\pm$ 0.033 & 5.482 $\pm$ 0.081 & \textbf{5.206} $\pm$ 0.035 & 5.416 $\pm$ 0.062 & 5.365 $\pm$ 0.038 & 6.042 $\pm$ 0.124 & 5.536 $\pm$ 0.075 & \underline{5.277} $\pm$ 0.024\\
\cmidrule(lr){2-10}
 & Avg. & 4.154 $\pm$ 0.020 & 4.270 $\pm$ 0.045 & \textbf{4.121} $\pm$ 0.022 & 4.265 $\pm$ 0.024 & 4.233 $\pm$ 0.031 & 4.801 $\pm$ 0.083 & 4.399 $\pm$ 0.035 & \underline{4.137} $\pm$ 0.015\\
\bottomrule
\hline
\end{tabular}
}

\end{minipage}
\end{adjustbox}
\end{center}
\end{table*}

\section{Handling of Missing Values}
\label{appendix:missing}
In the case of time series data, missing values at each station $s \in S_T\cup S_C$ at $t'\in\left\{ t-T_t,...,t \right\}$ are filled with valid observations from the nearest station at $t'$. 
In this case, to distinguish between actual observed values and imputed values, a missing value indicator $\boldsymbol{m}_s^{(t')}\in\{0,1\}^{d_t}$ is introduced, where $d_t$ denotes the number of observed values in a ground observation sensor.
This multi-hot vector indicates which values among $PM_{2.5}$ value and other observation values are originally missing for each station $s$ at time $t'$ and is used in constructing the input time series data.
For AOD images, missing values do not occur independently like ground observations but can appear simultaneously over a wide area, making the proposed imputation method inaccurate. 
Thus, we fill the missing values with -1, as it explicitly falls outside the typical AOD range (about 0 to 4).

\section{Additional Experimental Settings}\label{appendix:exp_setting}

In this section, we introduce detailed settings for training \method and baseline methods in Section~V-A, including hyperparameters.

For pre-training image models DeepRaNE and SimVP, we followed the training scheme of ASOC+ \cite{ko2022deep}.
We used Mean Squared Error (MSE) loss and the Adam \cite{2015-kingma} optimizer with a learning rate $2\times10^{-5}$.
We set the batch size to 20 and the number of training steps to 50,000.
For every 1,000 steps, we evaluated the model by calculating loss on the validation set and selected the model with the best performance.
The number of hidden channels of DeepRaNE was set to 32.

We reproduced the architectures of CrossViViT and GNN-LSTM from \cite{boussif2023improving} and \cite{teng202372}, respectively, and adapted their implementations to match our experimental settings. 
Our task requires station-wise multivariate forecasting over multiple monitoring stations; therefore, we adopt CrossViViT-MS, a station-wise multi-station adaptation of CrossViViT, as a multimodal baseline. For GNN-LSTM, we constructed graphs with stations as nodes, edges between stations, and the speed and direction of wind as the edge weights. To ensure a fair comparison with our method, we used only the ground-based observations on air quality and AOD image.
We used Mean Squared Error (MSE) loss and the Adam \cite{2015-kingma} optimizer with a learning rate $10^{-3}$ for CrossViViT, AirFormer, and GNN-LSTM.

We used the modified focal-R L1 loss in Section~IV-D with hyperparameters $\beta=0.25$ and $\gamma=2$ and used the Adam optimizer with a learning rate $10^{-3}$ for all other training processes.
We set the batch size to 20 for ASOC+ and 120 for other models.
We set the maximum number of epochs to 200 with early stopping if there was no performance gain for 5 epochs.
For ASOC+, we set the hidden dimension for LSTM cells to 64 and the number of heads for the attention blocks to 4.
For \method, we set the hidden dimension for LSTM cells to 128.

For all time-series forecasting baseline methods, we follow their original hyperparameter settings without additional tuning. Specifically, the Transformer uses a model dimension of 64 with 8 attention heads and 2 layers. TimesNet uses 2 TimesBlocks with a feed-forward dimension of 32, while TimeMixer uses 2 PDM blocks with a feed-forward dimension of 32.

\section{Evaluation Using Extra Metrics}\label{appendix:add_eval}
The classification metrics used in the main paper, the critical success index (CSI) and F1 score, are defined for each cumulative class $c$ as:
\\[-2mm]
\begin{equation}
    \text{CSI}_{c} = \frac {\text{TP}_{c}}  {\text{TP}_{c} + \text{FP}_{c} + \text{FN}_{c}},~~\text{F1}_{c} = \frac {2 \times \text{TP}_{c}}  {2 \times \text{TP}_{c} + \text{FP}_{c} + \text{FN}_{c}}, \nonumber
\end{equation}
\\[-4mm]
where $\text{TP}_{c}, \text{FP}_{c}, \text{FN}_{c}$ stand for the counts of true positives, false positives, and false negatives, respectively, for each cumulative class $c$.
\begin{table*}[!t]
\captionsetup{font=small}
\begin{center}
\begin{minipage}{\textwidth}
\centering
\caption{Ablation study results in terms of extra metrics. 
Results are reported as mean $\pm$ standard deviation over three random seeds.
For metrics with an upward arrow ($\uparrow$), higher values indicate better performance, whereas for those with a downward arrow ($\downarrow$), lower values are preferable.
In each setting, the best and the second-best performances are in \textbf{bold} and \underline{underlined}.}
\label{tab:abl_global}%
\setlength{\tabcolsep}{2pt}
\setlength{\aboverulesep}{0.5ex}   
\setlength{\belowrulesep}{0.5ex}   
\resizebox{\textwidth}{!}{
\begin{tabular}{c|c|c|c|c|c|c|c|c|c}
\toprule
\multicolumn{2}{c|}{Metric} & w/o Sat. & w/o Dec. & w/o LN & w/o Curr. & w/o HP & w/o HP+Under & w/o HP+Over & \textbf{\method (Proposed)}\\

\midrule
\multirow[c]{4}{*}{\textbf{Class.}} 
& ACC ($\uparrow$) & 0.809 $\pm$ 0.001 & 0.803 $\pm$ 0.002 & \underline{0.810} $\pm$ 0.002 & 0.804 $\pm$ 0.001 & 0.805 $\pm$ 0.002 & 0.779 $\pm$ 0.005 & 0.799 $\pm$ 0.002 & \textbf{0.810} $\pm$ 0.001\\
& POD ($\uparrow$) & \textbf{0.737} $\pm$ 0.012 & 0.728 $\pm$ 0.005 & 0.723 $\pm$ 0.009 & 0.724 $\pm$ 0.012 & 0.726 $\pm$ 0.009 & 0.703 $\pm$ 0.004 & 0.716 $\pm$ 0.005 & \underline{0.733} $\pm$ 0.006\\
& FAR ($\downarrow$) & 0.208 $\pm$ 0.007 & 0.214 $\pm$ 0.007 & \textbf{0.192} $\pm$ 0.011 & 0.210 $\pm$ 0.015 & 0.207 $\pm$ 0.008 & 0.257 $\pm$ 0.008 & 0.227 $\pm$ 0.001 & \underline{0.200} $\pm$ 0.008\\
& F1 ($\uparrow$) & 0.763 $\pm$ 0.004 & 0.756 $\pm$ 0.002 & \underline{0.763} $\pm$ 0.001 & 0.756 $\pm$ 0.001 & 0.758 $\pm$ 0.001 & 0.722 $\pm$ 0.003 & 0.743 $\pm$ 0.003 & \textbf{0.765} $\pm$ 0.001\\
\midrule
\multirow[c]{4}{*}{\textbf{Reg.}} 
& RMSE ($\downarrow$) & 6.548 $\pm$ 0.035 & 6.700 $\pm$ 0.073 & \textbf{6.500} $\pm$ 0.020 & 6.718 $\pm$ 0.055 & 6.648 $\pm$ 0.024 & 7.474 $\pm$ 0.115 & 7.005 $\pm$ 0.078 & \underline{6.510} $\pm$ 0.040\\
& NME ($\downarrow$) & 22.330 $\pm$ 0.109 & 22.955 $\pm$ 0.241 & \textbf{22.152} $\pm$ 0.118 & 22.928 $\pm$ 0.128 & 22.756 $\pm$ 0.166 & 25.807 $\pm$ 0.448 & 23.650 $\pm$ 0.189 & \underline{22.240} $\pm$ 0.080\\
& $\rho$ ($\uparrow$) & 0.898 $\pm$ 0.001 & 0.893 $\pm$ 0.002 & \underline{0.899} $\pm$ 0.001 & 0.892 $\pm$ 0.002 & 0.893 $\pm$ 0.001 & 0.864 $\pm$ 0.004 & 0.881 $\pm$ 0.003 & \textbf{0.900} $\pm$ 0.002\\
\bottomrule

\end{tabular}
}

\end{minipage}
\end{center}
\end{table*}

In this section, we also introduce evaluation results using extra evaluation metrics. 
For extra evaluation metrics, we use four classification metrics: accuracy (ACC), probability of detection (POD), false alarm rate (FAR), and F1 score, and three regression metrics: RMSE, normalized mean error (NME), and Pearson correlation coefficient ($\rho$).
For extra evaluation metrics, we simply evaluate once for all prediction lead times.
ACC is defined as the ratio of correct class prediction based on 4 classes in Section~V-A: \textit{Severity 1, 2, 3} and \textit{4}.
Other classification metrics, POD, FAR, and F1 score, focus on predicting extreme air pollution of \textit{Severity 3 or worse}, which are defined as follows:
\begin{align*}
    \text{POD} = &\frac {\text{TP}}  {\text{TP} + \text{FN}},~~\text{FAR} = \frac {\text{FP}}  {\text{TP} + \text{FP}}, \\
    &\text{F1} = \frac {2 \times \text{TP}}  {2 \times \text{TP} + \text{FP} + \text{FN}}, 
\end{align*}
where $\text{TP}, \text{FP}, \text{FN}$ stand for the counts of true positives, false positives, and false negatives, respectively, for air pollution of \textit{Severity 3 or worse}.
NME, $\rho$ is defined as:
\begin{align*}
        &\text{NME} = \frac{\sum\vert\mat{\hat{P}}_{\textit{T}} - \mat{P}_{\textit{T}}\vert}{\sum\mat{P}_{\textit{T}}} \times 100, \\
    \rho= &\frac{\sum((\mat{\hat{P}}_{\textit{T}} - \mu_{\mat{\hat{P}}_{\textit{T}}}) \times ( \mat{P}_{\textit{T}} - \mu_{{\mat{P}}_{\textit{T}}}))} {\sqrt{\sum(\mat{\hat{P}}_{\textit{T}} - \mu_{\mat{\hat{P}}_{\textit{T}}})^2 \times \sum(\mat{P}_{\textit{T}} - \mu_{\mat{P}_{\textit{T}}})^2 }},
\end{align*}
where $\mat{P}_{\textit{T}}, \mat{\hat{P}}_{\textit{T}}$ each denotes all ground truth $PM_{2.5}$ values and predicted $PM_{2.5}$ values respectively, 
and $\mu_{{\mat{P}}_{\textit{T}}}$, $\mu_{\mat{\hat{P}}_{\textit{T}}}$ each denotes the mean value of ground truth $PM_{2.5}$ values and predicted $PM_{2.5}$ values respectively.

Table~\ref{tab:res_class_copy}, Table~\ref{tab:res_reg} and Table~\ref{tab:res_global} present the evaluation results in comparison with the baseline models.
\method performs the best for every metric except for FAR.
However, AirFormer, which achieves the best FAR, records the lowest POD and F1 score among the models, suggesting that it simply underestimates severe air pollution. 

Table~\ref{tab:abl_class}, Table~\ref{tab:abl_reg} and  Table~\ref{tab:abl_global} present the evaluation results in comparison with the ablation models, which are described in Section~V-C.
\method achieves the best or second-best performance for all metrics.
Overall, \method provides strong and balanced performance for extreme air pollution nowcasting.

\setlength{\tabcolsep}{3.0pt} 
\begin{table*}[!t]
\captionsetup{font=small}
\begin{center}
\begin{minipage}
{\textwidth}
\centering
\caption{Hyperparameter sensitivity test results in terms of extra metrics. For metrics with an upward arrow ($\uparrow$), higher values correspond to better performance, whereas for those with a downward arrow ($\downarrow$), lower values are preferable.
In each setting, the best performance is in \textbf{bold}.}
\label{tab:hyperparameters}%
\resizebox{0.8\textwidth}{!}{
\begin{tabular}{c|c|cccc|ccc|ccc}
\hline
\multicolumn{2}{c|}{\multirow{2}{*}{\textbf{Metric}}} & \multicolumn{4}{c|}{Input Length ($T_t$)} & \multicolumn{3}{c|}{Hidden Dimension ($d_h$)} & \multicolumn{3}{c}{Gamma ($\gamma$)} \\
\cline{3-12}
\multicolumn{2}{c|}{} & 4 & 7 & 13 & 25 & 64 & 128 & 256 & 1 & 2 & 3 \\
\hline
\multirow{4}{*}{\textbf{Class.}} 
& ACC ($\uparrow$) & 0.801 & \textbf{0.812} & 0.811 & \textbf{0.812} & 0.805 & \textbf{0.812} & 0.801 & 0.806 & \textbf{0.812} & 0.808\\
& POD ($\uparrow$) & 0.730 & 0.729 & 0.727 & \textbf{0.737} & 0.728 & 0.729 & \textbf{0.736} & \textbf{0.748} & 0.729 & 0.728\\
& FAR ($\downarrow$) & 0.219 & \textbf{0.192} & 0.197 & 0.194 & 0.207 & \textbf{0.192} & 0.228 & 0.220 & \textbf{0.192} & 0.205\\
& F1 ($\uparrow$) & 0.754 & 0.766 & 0.763 & \textbf{0.770} & 0.759 & \textbf{0.766} & 0.754 & 0.764 & \textbf{0.766} & 0.760\\
\hline
\multirow{3}{*}{\textbf{Reg.}} 
& RMSE ($\downarrow$) & 6.712 & 6.444 & 6.463 & \textbf{6.346} & 6.672 & \textbf{6.444} & 6.755 & 6.571 & \textbf{6.444} & 6.539\\
& NME ($\downarrow$) & 35.747 & \textbf{34.225} & 34.716 & 35.765 & 35.383 & \textbf{34.225} & 36.460 & 35.443 & \textbf{34.225} & 34.617\\
& $\rho$ ($\uparrow$) & 0.893 & 0.901 & 0.901 & \textbf{0.905} & 0.894 & \textbf{0.901} & 0.891 & 0.897 & \textbf{0.901} & 0.898\\
\hline
\end{tabular}
}

\end{minipage}
\end{center}
\end{table*}

\section{Hyperparameter Sensitivity}\label{appendix:HP_sensitivity}
In this section, we evaluate the sensitivity of several hyperparameters in \method, including the input time-series length, the number of hidden dimensions, and the focal loss parameter $\gamma$. As shown in Table~\ref{tab:hyperparameters}, increasing the input time-series length generally improves performance, although the gains are marginal. Similarly, the results indicate that \method is relatively insensitive to the choice of hidden dimension size and the value of $\gamma$, exhibiting stable performance across a diverse range of hyperparameter settings.

\begin{figure*}[!t]
    \centering
    \includegraphics[width=0.95\textwidth]{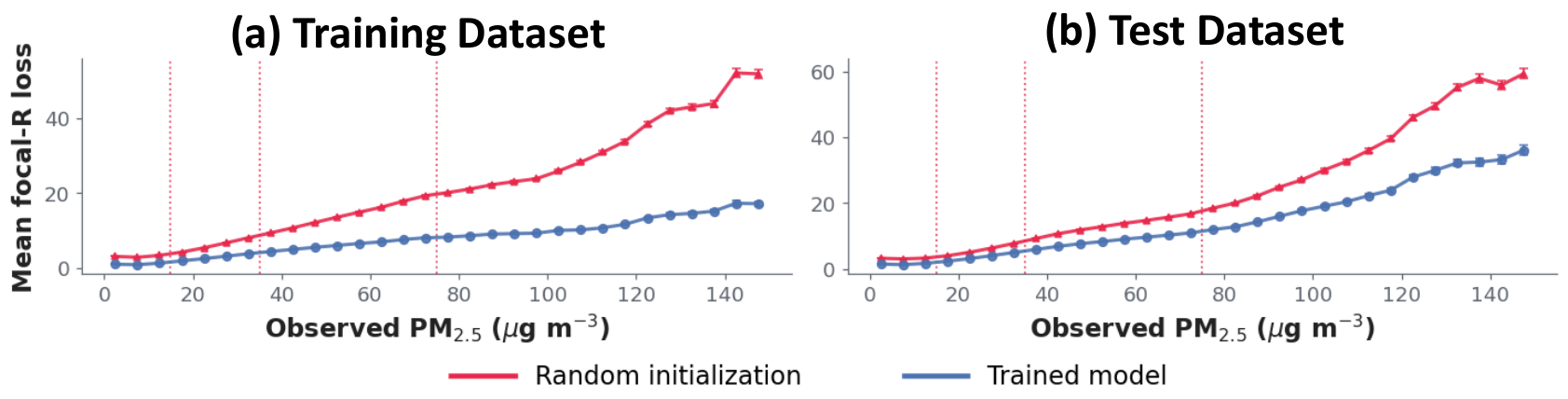}
    \caption{Mean focal-R loss across observed $PM_{2.5}$ concentrations on the (a) training and (b) test sets. Red triangles and blue circles represent \method at random initialization and after training, respectively. Vertical dotted lines indicate the severity boundaries at 15, 35, and 75 $\mu g/m^{3}$.}
    \label{fig:focal_analysis}
\end{figure*}

\section{Analysis of the Error-Adaptive Loss}
To examine the motivation for the error-adaptive loss in Eq.~\eqref{eq:focalloss}, we evaluate \method at random initialization and after training, and compare the mean focal-R loss across observed $PM_{2.5}$ concentrations. 
As shown in Fig. 5, the mean loss generally increases with concentration on both the training and test sets, with larger losses in the Severity 3 and 4 ranges. 
The trained model yields lower losses across the concentration range, with particularly large absolute reductions at high concentrations. 
These observations indicate larger per-sample loss contributions from high-pollution cases and support the rationale for using error-adaptive weighting to emphasize difficult observations.




\end{document}